\pdfoutput=1
\documentclass{article}
\usepackage{iclr2027_conference,times}
\usepackage{amsmath,amssymb,mathtools}
\usepackage{booktabs,multirow,array}
\usepackage{graphicx,xcolor}
\usepackage{float}
\floatstyle{ruled}
\newfloat{algorithm}{tbp}{loa}
\floatname{algorithm}{Algorithm}
\DeclareGraphicsExtensions{.pdf,.png}
\usepackage{url}
\usepackage{hyperref}
\hypersetup{colorlinks=true,citecolor=blue!55!black,linkcolor=blue!55!black,urlcolor=blue!55!black}
\newcommand{\flint}{\textsc{Flint}}
\newcommand{\egam}{\textsc{Egam}}
\newcommand{\ind}{\mathbf{1}}
\newcommand{\diag}{\operatorname{diag}}
\newcommand{\rank}{\operatorname{rank}}
\newcommand{\sigmoid}{\operatorname{sigmoid}}
\newcommand{\flintfigure}{figures/figure1_flint_architecture}
\newcommand{\egamfigure}{figures/figure2_egam_architecture}

\title{Pay at the Event: Event-Conditioned\\Recurrent State Tracking\\and Associative Recall}
\author{Si Yong Lee$^{1}$, Ryangjin Lee$^{1}$, Yoon Seok Yang$^{2,}$\thanks{Corresponding author.} \\
$^{1}$Department of Computer Science, Stony Brook University \\
$^{2}$Department of Computer Science, The State University of New York, Korea \\
\texttt{siyong.lee@stonybrook.edu, yoonseok.yang@sunykorea.ac.kr}
}
\iclrfinalcopy

\begin{document}
\maketitle
\begin{abstract}
We introduce an event-conditioned recurrent block that separates transition work from associative storage.
\flint{} maintains a low-cost diagonal carry at every token while applying expressive Householder transformations only at selected events.
When the event gates are known before the scan, the recurrence can be reorganized around event boundaries, so the expensive transition work grows with the number of events and not with the sequence length.
\egam{} provides fixed-size associative memory through binary addressing, gated additive writes, and normalized slot reads.
In a shared-backbone block benchmark, the combined block achieves $1.2\times$ faster forward execution than Gated DeltaNet-2 at known-mask density $0.1$ and length $2048$.
Replacing memory-projection multiplications with additive and bitwise operations reduces mixer multiply-accumulates (MACs) from $0.865$M to $0.469$M per token and layer, with $1.262$M accumulate/bit operations, excluding the MLP.
Across three seeds, mean WikiText-103 perplexity changes from $26.705$
to $26.709$. On FineWeb-Edu, a 122.54M-parameter model trained on
1.007B tokens retains validation perplexity ($29.355$ to $29.366$, three seeds)
while reducing mixer MACs from $1.838$M to $1.047$M.
The combined task state is independent of context length and, at length $1024$, is approximately one-eighth the size of attention’s KV cache.
Synthetic tracking and recall tasks with learned gates test both functions within these budgets.
Code is available on \href{https://github.com/Brain-Inspired-Computing-Lab/FLINT-EGAM}{GitHub}.
\end{abstract}

\section{Introduction}
\label{sec:intro}

Attention's key--value cache grows with context length
\citep{vaswani2017attention}, whereas structured and diagonal state-space models
retain a fixed state \citep{gu2022s4,gu2022s4d}.
Simplified recurrent layers enable parallel processing
\citep{smith2023s5,orvieto2023lru}, while richer transitions improve
tracking at greater per-token cost
\citep{merrill2024illusion,grazzi2025deltaproduct}.
Matrix-state models such as DeltaNet apply their non-diagonal update at
every token $t\in[1,L]$ \citep{yang2024deltanet,grazzi2025deltaproduct}.
At tokens where the state only needs to carry or decay, this update adds
FLOPs and MACs without adding state capacity.
We ask: \emph{can a recurrent block
concentrate expressive update work at selected events and support
content-addressable recall with a bounded storage budget?}

In \emph{event-conditioned computation}, every token updates a diagonal
state, and learned gates decide at which tokens (events) the block applies a
richer transformation or writes to memory.
\emph{Tracking} composes updates in order, while \emph{recall} retrieves
an association when its key reappears \citep{arora2023zoology}.

Our block combines \flint{}, an event-conditioned recurrent mixer,
and \egam{} (Event-Gated Associative Memory), a binary-addressed
associative store, as successive
pre-norm residual updates followed by one MLP.
Binary memory reads and two-term additive power-of-two (APoT)
projections \citep{li2020apot} replace much of the additional multiplication with sparse additions and shift-add arithmetic. The proposed design targets recurrent inference and bounded-state operation. Efficient linear-time training of associative retrieval remains an open direction.

We make three contributions:
\begin{itemize}
\item \textbf{Transition work that scales with the number of events.} \flint{} couples a per-token diagonal carry with gated Householder transformations. An exact event-boundary schedule performs the expensive transition work only at the $E$ fired events, so this work grows with $E$ and not with the sequence length $L$.
\item \textbf{Fixed-size associative recall.} \egam{} combines binary addressing, gated additive writes, and normalized slot reads to provide associative retrieval under a context-independent storage budget.
\item \textbf{Measured tradeoffs.} Known-mask timing, learned-gate tracking tasks, and parameter-matched language models measure what event selection, storage size, and two-term arithmetic cost and buy, down to $0.469$M mixer MACs at $26.709$ PPL on WikiText-103 and a $43.0\%$ MAC reduction at retained perplexity on FineWeb-Edu.
\end{itemize}

\section{Related work}
\label{sec:related}

\paragraph{Efficient sequence models.}
Linear attention and Performer replace pairwise attention with feature-map
accumulation \citep{katharopoulos2020linear,choromanski2021performer}.
Mamba and its successors develop selective state-space updates and efficient
execution \citep{gu2024mamba,dao2024mamba2,lahoti2026mamba3}. Gated linear attention and xLSTM develop gated matrix memories
\citep{yang2024gla,beck2024xlstm}.

\paragraph{Expressive recurrent transitions.}
Transition structure affects tracking \citep{merrill2024illusion} and
parallelizability \citep{merrill2026parallel}.
DeltaNet and gated delta-rule models use structured matrix-state updates
\citep{yang2024deltanet,yang2025gdn,gdn2-2026}.
Negative eigenvalues expand state-tracking capabilities
\citep{grazzi2025unlocking}. DeltaProduct composes Householder factors
\citep{grazzi2025deltaproduct}, while PaTH uses accumulated Householder
transformations for positional encoding \citep{yang2025path}.
\flint{} couples this transition family to vector-state diagonal carry,
learned event selection, and an event-boundary schedule.

\paragraph{Adaptive computation.}
ACT allocates computation per input \citep{graves2016act}. Skip RNN
learns when to update state \citep{campos2018skip}.
SpikeMamba uses leaky integrate-and-fire (LIF) dynamics and spike-triggered accumulations for
biomedical sequence modeling \citep{lee2027spikemamba}. Here, the diagonal carry stays active at every token, and a prefix-computed shadow state supplies the context that selects non-diagonal events before the scan reaches them.

\paragraph{Associative memory and recall.}
Sparse distributed memory uses overlapping address regions
\citep{kanerva1988sdm}. Modern Hopfield networks and fast-weight models
connect associative retrieval to attention
\citep{ramsauer2021hopfield,schlag2021fastweights}.
Memorizing Transformers retrieve from an external key--value store
\citep{wu2022memorizing}, and Gated Slot Attention uses recurrent slot
memories \citep{zhang2024gsa}. Test-time training and Titans update
learnable memories \citep{sun2025ttt,titans2025}. Raven studies sparse
memory routing \citep{raven2026}. Recall benchmarks characterize the
resulting quality--efficiency tradeoffs \citep{arora2023zoology,arora2024based}.
\egam{} uses a fixed random binary codebook, gated additive writes, and
normalized slot reads to complement event-conditioned tracking.

\section{Allocating transition work and associative storage}
\label{sec:method}

\begin{figure}[t]
\centering
\includegraphics[width=\linewidth]{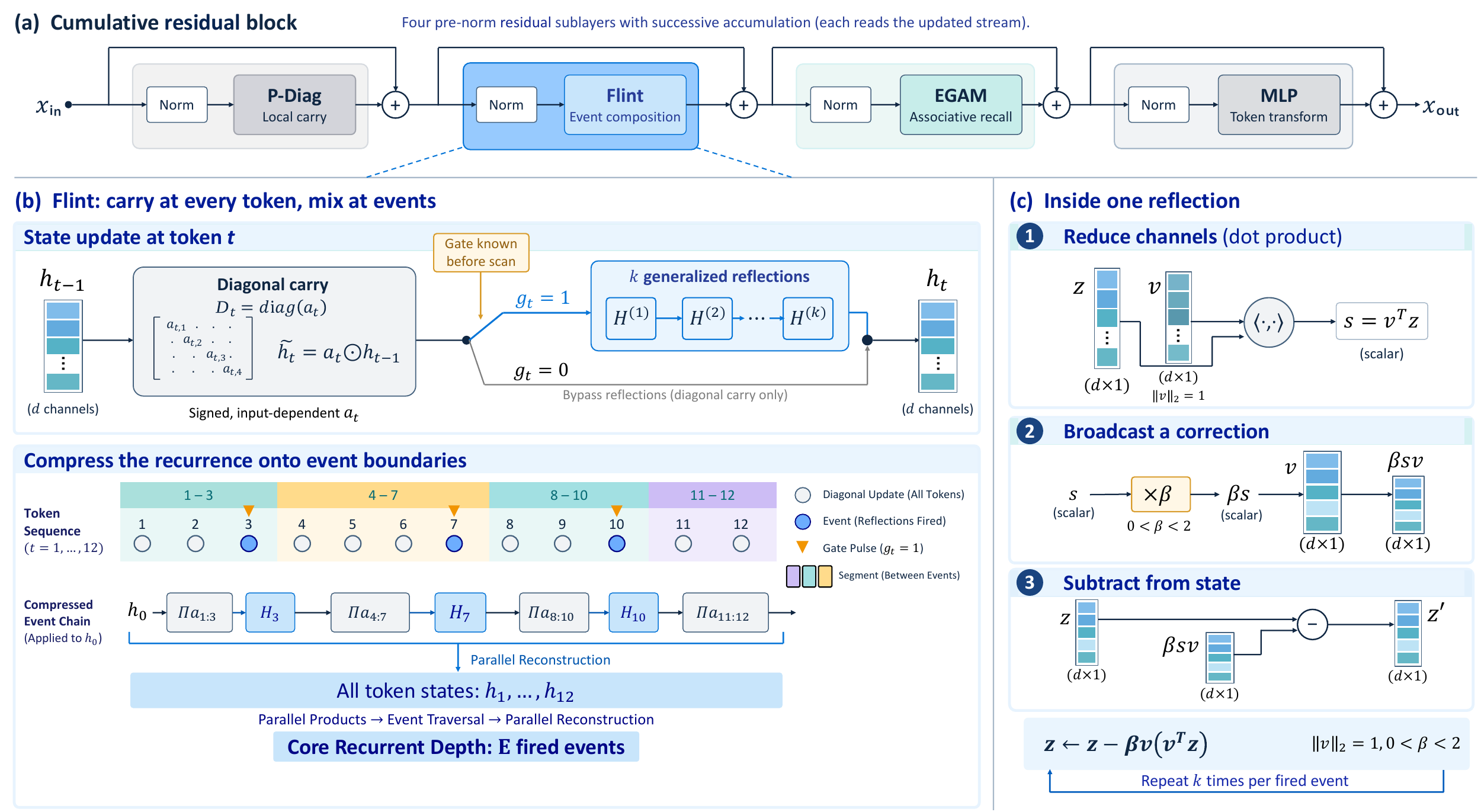}
\caption{\textbf{\flint{}: diagonal carry between events, reflections at events, and segment execution.}
(a) Successive pre-norm residual sublayers share one MLP.
(b) Per-token diagonal carry connects events with $k$ generalized
reflections, followed by parallel token reconstruction.
(c) A reflection uses a dot product and vector correction.
Depth $E$ excludes projections, gates, and gate-training counterfactuals.}
\label{fig:flint}
\end{figure}

\paragraph{Block organization.}
The language-model block applies successive pre-norm residual updates
$x\leftarrow x+F(\operatorname{Norm}(x))$ for PDiag, \flint{}, \egam{},
and an MLP (Figure~\ref{fig:flint}a). Each branch receives the updated
stream, and $x_t$ denotes its normalized input. Superscripts $P,F,E$
are branch labels.
PDiag supplies additive input through a state $p_t\in\mathbb R^{d_P}$:
\begin{equation}
p_t=a_t^P\odot p_{t-1}+u_t^P,\qquad
y_t^P=W_o^Pp_t+b_o^P,\qquad p_0=0,
\label{eq:pdiag}
\end{equation}
where $a_t^P=\sigmoid(W_a^Px_t+b_a^P)$ and $u_t^P=W_u^Px_t+b_u^P$.
\flint{} composes nonexpansive transitions, PDiag injects the additive input, and \egam{} provides addressable storage with its own budget.

\subsection{Flint: diagonal carry and gated composition}
\label{sec:flint}

Let $h_t\in\mathbb R^d$, with learned $h_0$. Input-dependent diagonal
carry and a hard event gate define
\begin{align}
\tilde h_t&=a_t\odot h_{t-1},&
a_t&=\tanh(W_ax_t),\label{eq:diagonal}\\
H_t&=H_{t,k}\cdots H_{t,1},&
\beta_{t,i}&=2\sigmoid(W_bx_t)_i,\qquad \|v_{t,i}\|_2=1,\label{eq:householder}\\
h_t&=[(1-g_t)I+g_tH_t]\tilde h_t,&
g_t&\in\{0,1\}.\label{eq:flint}
\end{align}
Here $H_{t,i}=I-\beta_{t,i}v_{t,i}v_{t,i}^{\top}$, applied in order
$i=1,\ldots,k$. Directions $v_{t,i}$ are normalized input projections, and affine-head biases are suppressed. The output is
$y_t^F=W_o^Fh_t+b_o^F$. The input reaches the composition state only through the transition and the gate. The additive input comes from PDiag.
A factor interpolates between identity and a full reflection as
$\beta$ varies from $0$ to $2$. Applying
$z\leftarrow z-\beta v(v^\top z)$ costs $O(d)$ without forming a
dense matrix, hence $O(kd)$ per fired event, excluding projections.

\paragraph{Expressiveness per event.}
\label{sec:rank}
Let $D_t=\diag(a_t)$ and $T_t=[I+g_t(H_t-I)]D_t$.
Each factor contributes at most one direction away from identity, so
\begin{equation}
\rank(H_t-I)\le k,\qquad
\rank(T_t-D_t)\le g_t k.
\label{eq:rank}
\end{equation}
Thus $k$ controls the rank of the event correction and its arithmetic
cost, and $g_t=0$ leaves only the diagonal carry. Appendix~\ref{app:rank}
proves the bound and gives group-representation reference budgets.

\paragraph{Norm control.}
The same factorization bounds state amplification without a dense
matrix constraint. For a unit direction $v$,
\begin{equation}
\|(I-\beta vv^\top)z\|_2^2
=\|z\|_2^2-\beta(2-\beta)(v^\top z)^2.
\label{eq:factor-norm}
\end{equation}
Thus $0\le\beta\le2$ makes each factor nonexpansive. Together with
$|a_{t,j}|\le1$, this gives
$\|h_t\|_2\le\|\tilde h_t\|_2\le\|h_{t-1}\|_2$ for either gate
decision. This bounds the composition state only. The residual stream also receives the PDiag, memory, and MLP outputs. Retention
over longer sequences is evaluated separately from this amplification bound.

\begin{figure}[t]
\centering
\includegraphics[width=\linewidth]{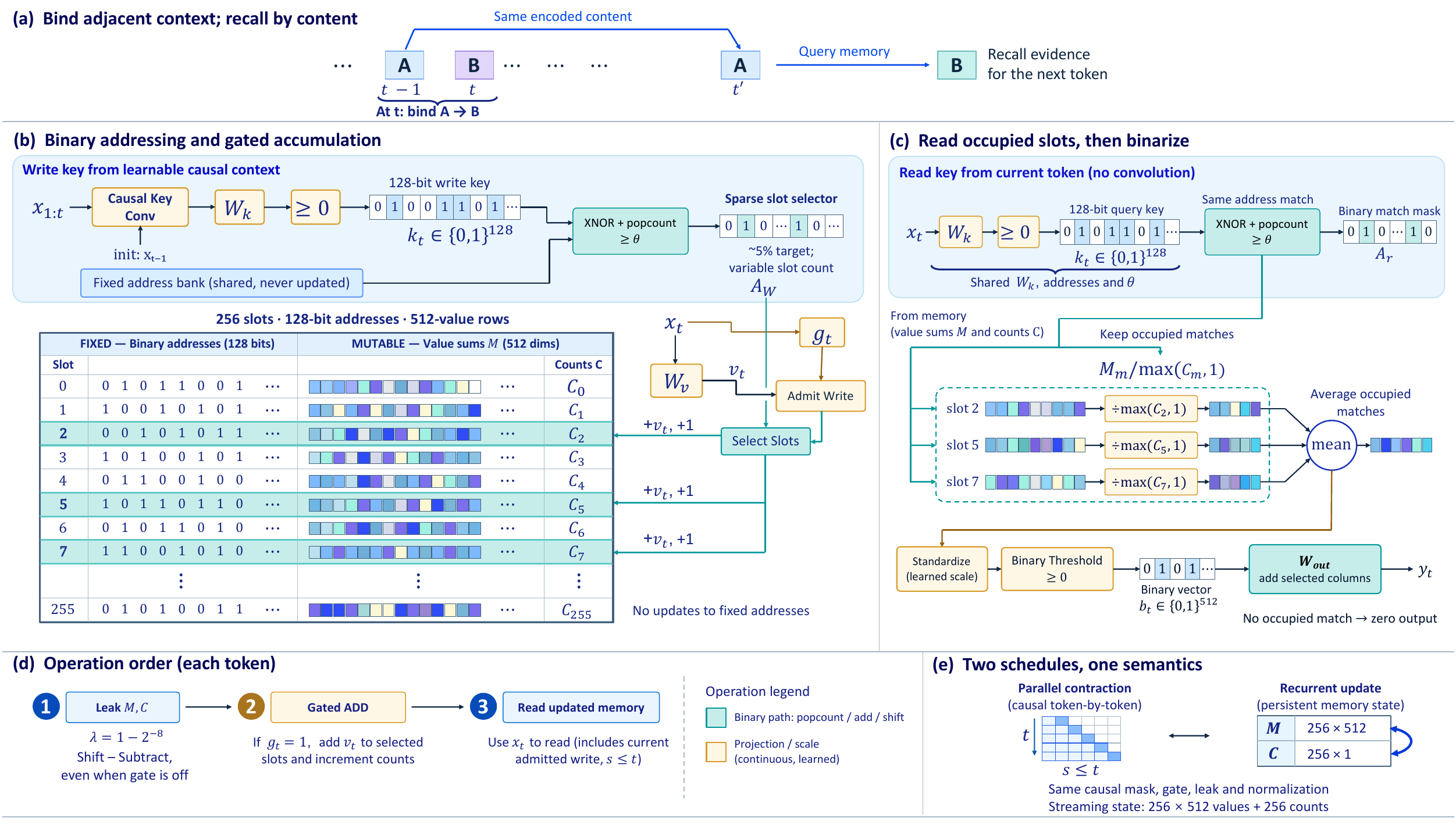}
\caption{\textbf{\egam{}: fixed-state recall through binary addressing and additive writes.}
(a--b) A fixed address bank routes gated writes to value sums and counts.
(c--d) Leak, write, and normalized binary read occur in order.
(e) Parallel and recurrent schedules evaluate the same read.
WikiText uses 128-bit keys, 256 slots, and 512-dimensional values.}
\label{fig:egam}
\end{figure}

\subsection{EGAM: binary-addressed associative writes and reads}
\label{sec:egam}

Each of $N$ slots has a fixed random binary address
$b_m\in\{0,1\}^{d_k}$ and mutable accumulators
$M_{t,m}\in\mathbb R^{d_v}$ and $C_{t,m}$, initialized to zero (Figure~\ref{fig:egam}).
Thresholding a learned projection gives binary write and query codes.
The write path first applies a causal two-tap convolution initialized
as a one-token shift. The query uses the current input with the same
projection and no convolution. This initially binds a value to its
preceding key while allowing the key features to adapt.
Writing selects slots by
$A^w_{t,m}=\ind[\operatorname{popcount}(\operatorname{XNOR}(k_t,b_m))
\ge\theta]$, and $A^r$ applies the same rule to the query code.
With $v_t=W_vx_t$ and a binary write gate $g^w_t$,
\begin{equation}
M_{t,m}=\lambda M_{t-1,m}+g^w_tA^w_{t,m}v_t,\qquad
C_{t,m}=\lambda C_{t-1,m}+g^w_tA^w_{t,m}.
\label{eq:memory}
\end{equation}
Every token leaks both accumulators, adds any admitted write, then
reads the updated memory, including the current write. The read
averages normalized values over occupied matching slots:
\begin{equation}
r_t=\frac{1}{\max(N_t,1)}\sum_m
A^r_{t,m}\ind[C_{t,m}>0]\frac{M_{t,m}}{\max(C_{t,m},1)},\qquad
N_t=\sum_m A^r_{t,m}\ind[C_{t,m}>0].
\label{eq:read}
\end{equation}
Standardization across value channels, with learned scalar scale and
bias, produces a binary read. Its output is a sum of selected columns:
\begin{equation}
b_t^{\rm out}=\ind[\gamma\operatorname{Std}(r_t)+\delta\ge0],\qquad
y_t^E=\ind[N_t>0]\sum_{j:b_{t,j}^{\rm out}=1}W^E_{o,:,j}.
\label{eq:binary-readout}
\end{equation}
Here $\operatorname{Std}$ denotes channel standardization
(Appendix~\ref{app:implementation}), and an empty match returns zero.
Address matching uses popcounts, writes use selected additions, and
Eq.~\eqref{eq:binary-readout} needs no input--weight multiplication.
Both language-model configurations use $N=256$, $d_k=128$, and
$\theta=64+\Phi^{-1}(0.95)\sqrt{32}$, calibrated to a nominal
$5\%$ activation fraction ($\Phi$: standard normal CDF).
Leak $\lambda=1-2^{-8}$ uses shift--subtract. The value width $d_v$ is $512$
on WikiText and $768$ on FineWeb-Edu.
Synthetic recall uses $\lambda=1$.

\subsection{Learning the allocation}
\label{sec:allocation}

\paragraph{Event gate.}
The language model uses a shadow-state threshold,
\begin{equation}
\hat h_t=\left(\prod_{s=1}^{t}a_s\right)\odot h_0,\qquad
z_t=w_g^\top x_t+w_{gh}^\top\hat h_t+b,\qquad g_t=\ind[z_t>0].
\label{eq:shadow}
\end{equation}
The shared-$W_a$ shadow is prefix-computable. The gates condition on this shadow and on the residual $x_t$, not on this layer's reflected state, so they are available before the scan.
Synthetic controls use input-only, LIF, and
true-state gates. LIF adds a scalar side-scan, and true-state gates depend
on the evolving composition state (Appendix~\ref{app:protocol}).

\paragraph{Write gate and surrogates.}
The LM write gate uses input-local features:
$\mu_t=\frac15\sum_{j=0}^4x_{t-j}^{\odot2}$ and
$\Delta_t=|x_t-x_{t-1}|$, with zero padding and $\Delta_1=0$.
Its score is $z_t^w=w^\top[\mu_t;\Delta_t]+b$ and
$g_t^w=\ind[\sigmoid(z_t^w)\ge0.5]$, available before memory updates.
For the LM event/write gates, hard forward decisions use the
straight-through form $g_{\rm hard}+p-\operatorname{sg}(p)$ with
$p=\sigmoid(z)$ and stop-gradient $\operatorname{sg}$.
Key, address, and binary-read thresholds instead use arctangent
surrogates specified in Appendix~\ref{app:implementation}.

The LM objective couples next-token prediction to event rate and a
minimum write rate:
\begin{equation}
\mathcal L=\mathcal L_{\rm CE}
+\eta_F(\bar g_F-\rho_F)^2
+\frac{\eta_W}{n_E}\sum_{\ell=1}^{n_E}
\left[\max\left(0,1-\frac{\bar g^w_\ell}{\rho_W}\right)\right]^2.
\label{eq:allocation-loss}
\end{equation}
Here $\bar g_F$ averages event gates over layers, batch, and tokens. The term $\bar g^w_\ell$ averages writes in memory layer $\ell$, and $n_E$ counts memory layers. The event target is $\rho_F=0.1$, and $\rho_W=0.05$ is a write \emph{floor} and not a sparsity target.
Coefficients and optimizer settings are in Appendix~\ref{app:lm-eval}.
Synthetic tracking uses target $1.2\rho$ without event-position
labels. Oracle gates receive event indicators only as references.

\begingroup
\section{Efficient execution and resource scaling}
\label{sec:execution}

\subsection{Exact event-boundary execution}
\label{sec:scan}

When hard gates are available before scanning the composition state,
let $e_1<\cdots<e_E$ be the fired positions, $e_0=0$, and $s_j=h_{e_j}$.
Algorithm~\ref{alg:event} folds diagonal segments and traverses event
boundaries. With $j(t)=|\{j:e_j\le t\}|$, it reconstructs every token as
\begin{equation}
h_t=\left(\prod_{s=e_{j(t)}+1}^{t}a_s\right)\odot s_{j(t)}.
\label{eq:reconstruct}
\end{equation}
Empty products are ones, covering $E=0$ and trailing segments.

\begin{algorithm}[H]
\caption{Event-boundary \flint{} forward for precomputed hard gates}
\label{alg:event}
\small
\begin{tabular}{@{}r@{\quad}p{0.93\linewidth}@{}}
& \textbf{Input:} $h_0$, diagonal factors $a_{1:L}$, hard gates $g_{1:L}$,
and event directions/strengths $(v_{e_j,i},\beta_{e_j,i})$.\\
1 & Extract $e_1<\cdots<e_E$ where $g_t=1$, and set $e_0=0$, $s_0=h_0$.\\
2 & Compute $q_j=\prod_{s=e_{j-1}+1}^{e_j}a_s$ and within-segment
prefixes in parallel, including the trailing segment.\\
3 & \textbf{for} $j=1,\ldots,E$ \textbf{do}\\
4 & \quad $z\leftarrow q_j\odot s_{j-1}$\\
5 & \quad \textbf{for} $i=1,\ldots,k$ \textbf{do}
$z\leftarrow z-\beta_{e_j,i}v_{e_j,i}(v_{e_j,i}^{\top}z)$\\
6 & \quad $s_j\leftarrow z$\\
7 & Reconstruct all $h_t$ by Eq.~\eqref{eq:reconstruct} in parallel and return $y_t^F=W_o^Fh_t+b_o^F$.\\
\end{tabular}
\end{algorithm}

\paragraph{Exactness and work.}
Algorithm~\ref{alg:event} equals Eq.~\eqref{eq:flint} in exact arithmetic for fixed coefficients and hard gates. If $s_{j-1}=h_{e_{j-1}}$, then $s_j=H_{e_j}(q_j\odot s_{j-1})=h_{e_j}$, and induction with Eq.~\eqref{eq:reconstruct} covers the tokens in between.
With realized rate $\rho_g=E/L$, its state work, excluding projections
and gate computation, is
\begin{equation}
W_{\rm state}=O(Ld)+O(Ekd),\qquad
W_{\rm state}/L=O(d)+O(\rho_gkd).
\label{eq:event-cost}
\end{equation}
For fixed $k$, traversal has $E$ dependent stages per sequence, or
$\max_bE_b$ in a padded batch. Prefixes, projections, gates, and
reconstruction remain token-wise. Gate availability follows
Section~\ref{sec:allocation}, and Appendix~\ref{app:implementation} gives the scan numerics.

\paragraph{Learning a gate.}
For the relaxed gate, holding other factors fixed gives
\begin{equation}
\frac{\partial[\tilde h_t+g_t(H_t-I)\tilde h_t]}{\partial g_t}
=(H_t-I)\tilde h_t.
\label{eq:gate-gradient}
\end{equation}
The surrogate therefore evaluates transformations at unfired positions that inference skips. Known-mask timing and learned-gate training throughput thus measure different execution paths.

\setlength{\textfloatsep}{10pt plus 2pt minus 2pt}
\setlength{\floatsep}{8pt plus 2pt minus 2pt}
\begin{table}[!t]
\centering
\setlength{\abovecaptionskip}{2pt}
\small
\caption{\textbf{Shared-backbone block latency.}
Batch $128$, width $128$, known-mask $\rho=0.1$. Median ms on an
NVIDIA RTX PRO 6000 Blackwell Workstation Edition GPU (96\,GB).
Synthetic inputs with bf16 autocast. All rows include optimized PDiag,
normalization, and residuals. The MLP, embedding, and head are excluded. Bold marks the lowest value in each column.}
\label{tab:timing}
\setlength{\tabcolsep}{4pt}
\begin{tabular*}{\linewidth}{@{\extracolsep{\fill}}lrrrr@{}}
\toprule
 & Task state & Forward & \multicolumn{2}{c}{Forward + backward}\\
\cmidrule(lr){4-5}
Block & elements & $L=2048$ & $L=128$ & $L=2048$\\
\midrule
PDiag + \flint{} (ours) & \textbf{128} & \textbf{1.92} & \textbf{2.29} & \textbf{8.50}\\
PDiag + \flint{} + \egam{} (ours) & 33,152 & 4.48 & 4.35 & 21.39\\
PDiag + DeltaNet & 8,256 & 3.55 & 2.71 & 12.22\\
PDiag + Gated DeltaNet & 8,256 & 3.68 & 3.17 & 13.47\\
PDiag + Gated DeltaNet-2 & 8,256 & 5.39 & 3.57 & 21.54\\
PDiag + Gated DeltaProduct ($k=4$) & 8,256 & 7.75 & 3.47 & 25.51\\
\bottomrule
\end{tabular*}
\end{table}

\subsection{Parallel training and recurrent recall}
\label{sec:memory-schedule}

Expanding Eq.~\eqref{eq:memory} and substituting into the normalized
read yields a causal contraction over values:
\begin{equation}
r_t=\frac{\sum_{s=1}^{t}\omega_{t,s}v_s}{\max(N_t,1)},\qquad
\omega_{t,s}=\lambda^{t-s}g^w_s
\sum_m\frac{A^r_{t,m}\ind[C_{t,m}>0]A^w_{s,m}}{\max(C_{t,m},1)}.
\label{eq:memory-overlap}
\end{equation}
With query-time slot counts, this contraction equals the recurrent
read (Appendix~\ref{app:memory}). For one head and batch size $B$,
the dense schedule uses $O(BL^2(N+d_v))$ time and
$O(BL^2+BL(N+d_v))$ activation storage, excluding projections/addressing.
Streaming retains $BN(d_v+1)$ memory-state elements, independent of $L$.
The gated value-write work is
$d_v\sum_tg_t^w\|A_t^w\|_0$ additions, while addressing, leak, and
query reads remain token-wise.

\subsection{Arithmetic representation and state budgets}
\label{sec:arithmetic}

To reduce input-projection multiplication beyond the selected additions
in Eq.~\eqref{eq:binary-readout}, we apply post-training two-term APoT
\citep{li2020apot}:
\begin{equation}
\widetilde w=s(\epsilon_1 2^{e_1}+\epsilon_2 2^{e_2}),\qquad
\epsilon_i\in\{-1,0,1\}.
\label{eq:apot}
\end{equation}
The targets are the key convolution, tied key/query projection,
value projection, and write-gate projection. Power-of-two products admit shift-add evaluation. Operand representations,
shared scales, and normalization are specified separately
(Appendix~\ref{app:energy}).

Let $P$ denote their MAC budget, $R_{\rm FP},R_2$ the respective
residual memory budgets, and $A_0$ the original accumulate/bit budget:
\begin{equation}
C_{\rm MAC}^{E,\rm FP}=P+R_{\rm FP},\qquad
C_{\rm MAC}^{E,\rm 2term}=R_2,\qquad
C_{\rm AC}^{E,\rm 2term}=A_0+2P.
\label{eq:arithmetic-budget}
\end{equation}
At width $512$, $P=395264$, $R_{\rm FP}=8601.6$, and $R_2=7577.6$, a $98.1\%$ reduction
in the memory branch's MAC budget. The residual covers read variance,
gate-energy features, and per-slot normalization. FP32 APoT additions cost
$0.9$\,pJ each, and the full operation-type ledger yields
$3.24756$\,$\mu$J/token/layer for WikiText combined APoT
(counts and exclusions in Appendix~\ref{app:energy}).

For PDiag width $d_P$, \flint{} width $d$, and $N$ memory slots,
the combined task-state count is
\begin{equation}
S_{\rm task}=d_P+d+N(d_v+1),
\label{eq:state-budget}
\end{equation}
independent of context length $L$, whereas attention's KV cache has
$2d_{\rm model}L$ elements. Event rate, arithmetic representation,
and storage size thus control distinct resource budgets.

\section{Experiments}
\label{sec:experiments}

Synthetic state-tracking models use
$d_{\rm model}=128$, $d_{\rm state}=64$, and $k=4$ unless varied.
Training length is $128$ and batch size is $128$.
We report per-position and final-position accuracy separately.
A \emph{transition} marks a run whose training accuracy crosses a threshold, a flag distinct from
held-out accuracy. Best-cell results include transition counts.
Appendix~\ref{app:protocol} gives training and evaluation details.

\subsection{Measured efficiency of event-based execution}
\label{sec:efficiency}

Table~\ref{tab:timing} includes PDiag, normalization, and residuals for all rows.
Separate \flint{} sequential/segment checks agree within $3\times10^{-8}$
at $L=8192$, with identical predictions over $131$k positions, and the fused-backward error is below $7\times10^{-6}$ (Appendix~\ref{app:timing}).

At $L=2048$, \flint{} is $1.8\times$ faster forward and $1.4\times$
faster forward--backward than DeltaNet, and the combined block adds $256$-slot recall
at $4.48$\,ms forward (Table~\ref{tab:timing}, where state sizes differ).
A same-recurrence control freezing weights, inputs, and hard gates gives
FP32 recurrence speedups of $0.947\times$ at $L=1024$ and $1.837\times$
at $L=4096$ (batch $16$, Appendix~\ref{app:schedule-control}).
With learned gates and the complete trained models, a forward pass over
$16$ sequences of $4096$ tokens takes $213$\,ms for the WikiText combined
model against $170$\,ms for DeltaNet and $162$\,ms for Mamba2, and
$402$\,ms for the FineWeb-Edu combined model against $367$\,ms for Gated
DeltaNet-2 and $312$\,ms for Mamba2 (Appendix~\ref{app:latency}). The two-term shift-add path is measured on the FPGA-prototyped RV32 core of
Appendix~\ref{app:energy}. On that core, the combined mixer with int8 weights
takes $0.21$--$0.52\times$ the cycles per token of the Table~\ref{tab:lm}
baseline mixers, and $0.14$--$0.34\times$ with two-term weights.

\subsection{Tracking accuracy under learned event budgets}
\label{sec:gates}

A group word problem asks for the running product of tokens, each
non-identity with probability $\rho$. Contextual TOGGLE tokens switch
whether subsequent group tokens take effect, so the current token
alone does not determine whether it is an event.

\begin{table}[!t]
\centering
\setlength{\abovecaptionskip}{2pt}
\small
\caption{\textbf{Learned event selection on sparse $S_5$.}
$\rho=0.1$, $L=128$. Accuracy is the best cell over the learning-rate
and seed grid, and transition counts report all cells in each gate battery.
Inert fire is the selected cell's firing rate on inactive group tokens.
Oracle event positions are a reference. Learned gates receive an
aggregate rate target but no position labels.}
\label{tab:gates}
\begin{tabular}{llccc}
\toprule
Task & Gate & Position / final accuracy & Transitions & Inert fire\\
\midrule
Uniform & Oracle & 1.000 / 1.000 & 8/8 & --\\
 & LIF & 0.9998 / 0.9985 & 8/8 & --\\
 & Input threshold & 0.9983 / 0.9961 & 2/6 & --\\
 & MLP router & 0.868 / 0.690 & 3/4 & --\\
\midrule
Contextual & Oracle & 1.000 / 1.000 & 2/4 & --\\
 & Input threshold & 0.425 / 0.092 & 0/4 & 1.000\\
 & True-state threshold & 0.9999 / 1.0000 & 3/4 & 0.016\\
 & Shadow-state threshold & 0.9992 / 0.9980 & 1/4 & 0.000\\
\bottomrule
\end{tabular}
\end{table}

\paragraph{Uniform and contextual events.}
The LIF gate reaches $0.9985$ best final accuracy, transitions in all
eight uniform-event runs, and recalls at least $0.999$ of events
(Table~\ref{tab:gates}). Contextual true-state and shadow-state gates
reach near-perfect best-cell accuracy, whereas the input-only threshold does
not separate active from inert tokens. The shadow state is computed
before the scan. Transition counts report optimization reliability.
Feeding the event path a Bernoulli($0.12$) or every-eighth-token schedule
instead gives $0/8$ transitions and at most $0.244$ position accuracy
(Appendix~\ref{app:sweeps}).

\paragraph{Density, length, and reflection budget.}
Learned LIF gates reach best final accuracies of at least $0.991$
over $\rho=0.02$--$0.2$, a $10\times$ range.
Appendix~\ref{app:sweeps} reports the full density/reflection sweep and
held-out length degradation, and Appendix~\ref{app:gate-ablations} analyzes
fired updates and gate features.

\begin{table}[!t]
\centering
\setlength{\abovecaptionskip}{2pt}
\small
\caption{\textbf{Joint tracking and recall.}
Query accuracy ranges over four cells per row (two learning rates
and two seeds). Training length is $128$.
Store-once keys isolate composition plus retrieval, and rebinding tests
repeated writes to the same key in the additive store.}
\label{tab:joint}
\begin{tabular}{lllcc}
\toprule
Key protocol & Write gate & Tracking gate & $L=128$ & $L=512$\\
\midrule
Store once & Oracle & Oracle & 0.998--1.000 & 0.938--0.969\\
 & Learned & Oracle & 0.995--0.999 & 0.931--0.994\\
 & Learned & Learned & 0.998--1.000 & 0.969--0.992\\
\midrule
Rebinding & Oracle & Oracle & 0.835--0.905 & 0.308--0.385\\
 & Learned & Oracle & 0.699--0.860 & 0.257--0.352\\
\bottomrule
\end{tabular}
\end{table}

\subsection{Tracking and recall within a bounded state budget}
\label{sec:joint}

\paragraph{Recall with constant value-state size.}
On multi-query associative recall, \egam{} reaches $0.998$--$0.999$
mean query accuracy with $4$--$32$ pairs over eight seeds.
At $L=256$--$2048$, accuracy remains $0.998$--$0.999$ with
$32768$ value-state elements and a fixed $16$ pairs
(Appendix~\ref{app:recall-results}). Pair count and sequence length test
interference and retention, respectively, at the same state allocation.

\paragraph{Joint keyed state tracking.}
Group tokens update a running product. The token $\mathrm{STORE}_k$ binds it to
key $k$, and $\mathrm{QUERY}_k$ requests that saved product after further updates.
The mixer-only reference tracks at $0.9999$ but answers
queries at $0.211$, whereas the store-only reference binds correctly but
tracks at $0.090$.

With store-once keys, learning both gates gives $0.998$--$1.000$
query accuracy at training length and $0.969$--$0.992$ at $L=512$
(Table~\ref{tab:joint}). The tracking gate recalls all group events
while firing on $2.8\%$ of STORE/QUERY tokens, without position labels.
Rebinding separately tests the additive mixture of repeated writes.

\subsection{Language-model memory, arithmetic, and quality}
\label{sec:lm}

Eight-layer WikiText-103 models \citep{merity2017wikitext} use width
$512$ and $50.71$--$50.72$M parameters, matched by adjusting GELU MLP width.
Every arm sees approximately $236$M tokens in the same order at
$L=1024$. \flint{} uses $d_{\rm state}=128$ and $k=2$, and the final
\egam{} configuration follows Section~\ref{sec:egam}.

\paragraph{Recall at nearly the tracking-only MAC budget.}
Two-term memory projections reduce combined MACs from $0.865$M
to $0.469$M, only $7.6$k above Diagonal + \flint{} (Table~\ref{tab:resources}).
At this budget, the parameter-matched combined APoT model lowers PPL
from $36.736$ for Diagonal + \flint{} to $26.709$.
Equation~\eqref{eq:arithmetic-budget} gives the corresponding $1.262$M
AC/bit operations. The $131584$ task-state elements per layer
are independent of $L$ (Eq.~\eqref{eq:state-budget}), approximately
$8\times$ fewer than attention's KV cache at $L=1024$.

\noindent
Each combined checkpoint is evaluated before and after approximation
on identical batches. Mean SWDE/SQuAD extraction accuracy changes from
$2.01/5.47\%$ to $2.04/5.30\%$ (Table~\ref{tab:lm}).
Appendix~\ref{app:lm-eval} specifies the $40$-batch PPL evaluation and
extraction protocol adapted from \citet{arora2024based}.
Error bars in Figure~\ref{fig:efficiency-allocation}a show three-seed sample SD
for every model. Reference mixers are FP.

\begingroup
\setlength{\intextsep}{3pt}
\setlength{\abovecaptionskip}{2pt}
\setlength{\belowcaptionskip}{0pt}
\begin{figure}[H]
\noindent
\begin{minipage}[t]{\dimexpr0.5\textwidth-4pt\relax}
\vspace{0pt}
\textbf{Quality and arithmetic energy.}
At lower PPL, combined APoT uses $51\%$ less estimated mixer
arithmetic energy than float DeltaNet. Its FP-to-APoT shift reduces
this subtotal by $25\%$ (Figure~\ref{fig:efficiency-allocation}a), using the
three-seed combined ledger in Appendix~\ref{app:energy}.

\smallskip
\textbf{Quality across seeds.}
Combined PPL is $26.705\pm0.081$ before APoT and
$26.709\pm0.077$ after it across three seeds (mean $\pm$ sample SD). The
largest paired change is below $0.0077$.
\end{minipage}\hspace{4pt}%
\begin{minipage}[t]{0.5\textwidth}
\vspace{-4pt}
\centering
\includegraphics[width=\linewidth]{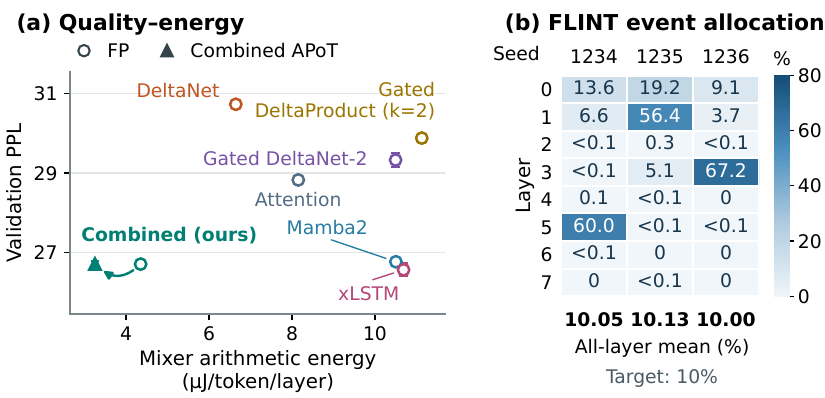}
\small
\caption{\textbf{WikiText-103: quality--energy tradeoffs and learned event allocation.}}
\label{fig:efficiency-allocation}
\end{minipage}
\end{figure}
\endgroup

\begin{table}[!t]
\centering
\setlength{\abovecaptionskip}{2pt}
\caption{\textbf{Language-model quality and mixer efficiency at 236M tokens.}
PPL, extraction (\%), and Train are means over three seeds.
Post-training APoT shares FP Train, and xLSTM budgets are layer means.
Diagonal + \textsc{Flint} is an ablation step toward the combined block and not a competing configuration. Bold marks the proposed two-term configuration.}
\label{tab:resources}
\label{tab:lm}
\fontsize{9}{11}\selectfont
\setlength{\tabcolsep}{2.0pt}
\renewcommand{\arraystretch}{1.0}
\begin{tabular*}{\linewidth}{@{\extracolsep{\fill}}lrrrrrrrr@{}}
\toprule
& \multicolumn{2}{c}{Quality--energy} & \multicolumn{3}{c}{Analytic mixer budget} & \multicolumn{2}{c}{Extraction (\%)} & Training\\
\cmidrule(lr){2-3}\cmidrule(lr){4-6}\cmidrule(lr){7-8}\cmidrule(l){9-9}
Mixer configuration & PPL $\downarrow$ & \shortstack{$E_{\rm arith}\!\downarrow$\\($\mu$J)} & \shortstack{MAC\\(M)} & \shortstack{AC\\(M)} & \shortstack{Task state\\(elements)} & SWDE & SQuAD & \shortstack{Train\\(k tok/s)}\\
\midrule
Diagonal reference & 40.739 & 0.90 & 0.197 & 0.000 & 128.0 & 1.80 & 1.17 & 116.1\\
Diagonal + \textsc{Flint} (ours) & 36.736 & 2.12 & 0.461 & 0.000 & 256.0 & 1.92 & 1.00 & 100.6\\
Diagonal + \textsc{Flint} + \textsc{Egam} (ours) & 26.705 & 4.35 & 0.865 & 0.472 & 131,584.0 & 2.01 & 5.47 & 91.6\\
\quad + 2-term APoT (ours) & \textbf{26.709} & \textbf{3.25} & \textbf{0.469} & 1.262 & 131,584.0 & 2.04 & 5.30 & 91.6\\
\midrule
DeltaNet & 30.726 & 6.64 & 1.445 & 0.000 & 65,664.0 & 2.25 & 5.57 & 107.9\\
Gated DeltaNet-2 & 29.325 & 10.50 & 2.296 & 0.000 & 65,664.0 & 2.01 & 6.03 & 99.4\\
Gated DeltaProduct ($k=2$) & 29.876 & 11.13 & 2.433 & 0.000 & 65,664.0 & 2.07 & 5.50 & 104.9\\
Mamba2 & 26.765 & 10.50 & 2.310 & 0.000 & 131,200.0 & 1.62 & 6.00 & 108.9\\
xLSTM adaptation & 26.562 & 10.69 & 2.372 & 0.000 & 230,659.5 & 1.71 & 5.73 & 55.5\\
Attention & 28.823 & 8.15 & 1.771 & 0.000 & 1,048,576.0 & 2.52 & 4.00 & 108.6\\
\bottomrule
\end{tabular*}
\par\smallskip\raggedright\fontsize{8}{9.5}\selectfont
$E_{\rm arith}$: estimated mixer arithmetic subtotal ($\mu$J/token/layer, \citealp{horowitz2014energy}).
Cost model: Appendix~\ref{app:energy}. Mixer budgets are per token and layer at $L=1024$.
\end{table}

\vspace{-13pt}
\paragraph{Learned allocation across layers.}
Over the same 40 validation batches per seed, combined FP global \flint{} event rates are $10.05\%$, $10.13\%$, and $10.00\%$ (Figure~\ref{fig:efficiency-allocation}b). Eq.~\eqref{eq:allocation-loss} constrains only this global mean, and the layer allocation differs by seed. Across seeds, the most active layer reaches an event rate of $56.4$--$67.2\%$ while the all-layer mean stays near $10\%$, so the model concentrates transition work in a few layers within the shared budget, and the transition work of Eq.~\eqref{eq:event-cost} still scales with the total event count.

\paragraph{Measured training throughput.}
Table~\ref{tab:lm}'s floating-point training throughput includes the MLP,
gate learning, and normalization. APoT quality uses approximated
weights evaluated in floating point, and its operation counts are analytic budgets.

\paragraph{Recurrent comparisons at similar perplexity.}
Shared-backbone Mamba2 \citep{dao2024mamba2} and xLSTM
\citep{beck2024xlstm} reach $26.765$ and $26.562$ mean WikiText PPL.
At $26.709$ PPL, combined APoT uses $69.1\%$ and $69.6\%$ less
estimated mixer arithmetic energy, respectively (Table~\ref{tab:lm}).
Combined APoT and FP Mamba2 use nearly identical task-state budgets
($131584$ versus $131200$ elements per layer).
At comparable perplexity, combined APoT requires $79.7\%$ fewer
mixer MACs within this storage budget.
Appendix~\ref{app:lm-eval} gives configurations and seed variability, and Appendix~\ref{app:additional-lm} reports paired approximation controls.
Separate supervised SQuAD EM/F1 results are in
Appendix~\ref{app:supervised-squad}.

\begin{table}[!t]
\centering
\setlength{\abovecaptionskip}{2pt}
\caption{\textbf{Controls at the Table~\ref{tab:lm} recipe.}
Three seeds each at 236M tokens. PPL is FP and two-term APoT, and MAC is the
analytic mixer budget per token and layer at $L=1024$ (FP / two-term).
Extraction (\%) follows Table~\ref{tab:lm} and was run for the two memory-only controls and GSA.
GSA is Gated Slot Attention \citep{zhang2024gsa}, selected like Mamba2 and xLSTM. Bold marks the lowest PPL and MAC.}
\label{tab:controls}
\fontsize{8}{10}\selectfont
\setlength{\tabcolsep}{1.5pt}
\renewcommand{\arraystretch}{1.0}
\begin{tabular*}{\linewidth}{@{\extracolsep{\fill}}lrrrrrrr@{}}
\toprule
Mixer configuration & \shortstack{PPL\\FP} & \shortstack{PPL\\APoT} & \shortstack{MAC (M)\\FP / 2-term} & \shortstack{Task state\\(elements)} & SWDE & SQuAD & \shortstack{Train\\(k tok/s)}\\
\midrule
\csname @@input\endcsname tables/controls_rows.tex
\midrule
Combined, learned events (Table~\ref{tab:lm}) & 26.705 & 26.709 & 0.865 / 0.469 & 131,584 & 2.01 & 5.47 & 91.6\\
\bottomrule
\end{tabular*}
\end{table}

\paragraph{Controls for event selection and memory.}
Table~\ref{tab:controls} trains four controls at the Table~\ref{tab:lm}
recipe and a Gated Slot Attention (GSA) baseline.
Removing the \flint{} branch at the combined width raises PPL in every
seed ($+0.048$, $+0.058$, $+0.090$). The gain is larger inside quoted speech. Against the
same-width model without \flint{}, the combined model is $0.40$ / $0.21$ /
$0.50$ PPL lower inside quotations and $0.01$ to $0.05$ lower outside, and
in two of the three seeds one \flint{} layer fires at quotation marks
(Appendix~\ref{app:flint-lm}). Spending the same parameters on the MLP
instead gives $26.487$. Perplexity does not measure the tracking that
Tables~\ref{tab:gates} and \ref{tab:joint} test. On sparse $S_5$ a block with the
Table~\ref{tab:lm} organization at the Table~\ref{tab:gates} width tracks the
permutation with its learned gate ($0.9997$ to $1.000$) and does not
without \flint{} ($0.18$ to $0.19$) or with a random schedule at the same
event rate ($0.26$ to $0.27$, Appendix~\ref{app:flint-lm}).
Fine-tuned on the same task, the trained language models of
Table~\ref{tab:controls} reach $0.954$ to $0.994$ accuracy with learned
events, at most $0.679$ with random or periodic events and at most $0.328$
without \flint{} (Table~\ref{tab:lm-s5}).
On WikiText-103, random and periodic schedules at the same event rate
reach $26.717$ and $26.653$, within seed variation of the learned
schedule. GSA at a matched $131200$-element state reaches $27.993$ with
$1.90$M mixer MACs. On FineWeb-Edu the same-width model without \flint{}
reaches $29.616$ against $29.355$ over three seeds, $+0.23$ to $+0.28$
per seed (Table~\ref{tab:fineweb}).

\subsection{Scaling arithmetic conversion to FineWeb-Edu}
\label{sec:fineweb}

We train twelve-layer, width-$768$ models (approximately $122.54$M parameters)
for $1.007$B tokens on a fixed FineWeb-Edu subset \citep{penedo2024fineweb}.
Table~\ref{tab:fineweb} compares three seeds per model on identical final-budget
validation batches, and Appendix~\ref{app:fineweb} specifies data, configurations and the per-seed values.
Combined FP-to-APoT PPL changes from $29.355$ to $29.366$ (three-seed means) while
mixer MACs decrease by $43.0\%$ and estimated arithmetic energy
from $9.17$ to $6.96\,\mu$J/token/layer. This extends paired quality
retention to a second corpus and larger model, with $197248$
task-state elements per layer independent of length.

\begin{table}[!t]
\centering
\setlength{\abovecaptionskip}{2pt}
\caption{\textbf{FineWeb-Edu quality and mixer efficiency at 1.007B tokens.}
Matched 122.54M models. PPL and Train are means over three seeds. Post-training APoT shares FP Train.
The last row removes the \flint{} branch from the combined model at the same width (three seeds). Bold marks the proposed two-term configuration.}
\label{tab:fineweb}
\fontsize{9}{11}\selectfont
\setlength{\tabcolsep}{3pt}
\renewcommand{\arraystretch}{1.0}
\begin{tabular*}{\linewidth}{@{\extracolsep{\fill}}lrrrrrr@{}}
\toprule
& \multicolumn{2}{c}{Quality--energy} & \multicolumn{3}{c}{Analytic mixer budget} & Training\\
\cmidrule(lr){2-3}\cmidrule(lr){4-6}\cmidrule(l){7-7}
Mixer configuration & PPL $\downarrow$ & \shortstack{$E_{\rm arith}\!\downarrow$\\($\mu$J)} & \shortstack{MAC\\(M)} & \shortstack{AC\\(M)} & \shortstack{Task state\\(elements)} & \shortstack{Train\\(k tok/s)}\\
\midrule
\csname @@input\endcsname tables/fineweb_rows.tex
\bottomrule
\end{tabular*}
\par\smallskip\raggedright\fontsize{8}{9.5}\selectfont
$E_{\rm arith}$: estimated mixer arithmetic subtotal ($\mu$J/token/layer, \citealp{horowitz2014energy}).
Cost model: Appendix~\ref{app:energy}. Mixer budgets are per token and layer at $L=1024$.
\end{table}

\section{Conclusion}

\flint{} and \egam{} separately allocate transition work and associative
storage. Per-token diagonal carry and gated Householder products admit
an exact event-boundary schedule for precomputed gates, and binary-addressed recall adds fixed-size storage with shift-add projections. Known-mask
execution and joint tasks evaluate the associated timing and quality.
Across three WikiText seeds, arithmetic conversion retains perplexity
while reducing mixer MACs from $0.865$M to $0.469$M per token and layer,
with $51\%$ lower estimated mixer arithmetic energy than float DeltaNet
at lower perplexity. At 122.54M parameters on FineWeb-Edu, paired
quality retention accompanies a $43.0\%$ MAC reduction. These results
support complementary control of transition work, storage, and arithmetic
across the two evaluated model scales and corpora.

\label{main-text-end}
\clearpage
\endgroup
\section*{Acknowledgments}
This work was supported by the Technology Innovation Program (RS-2026-25615326) funded by
the Ministry of Trade, Industry and Resources (MOTIR, Korea), and by the National
Research Foundation of Korea (NRF) grant funded by the Korean government (MSIT)
(RS-2026-25600356).

\section*{Reproducibility statement}
Sections~\ref{sec:method}--\ref{sec:execution} define the branch updates,
gate-training objective, execution algorithm, and resource budgets.
Appendix~\ref{app:math} derives the segment and memory schedules and
reflection budget. Appendix~\ref{app:protocol} supplies gate settings,
training and evaluation details, and reference configurations.
Appendix~\ref{app:analysis} provides supporting design analyses.
Appendix~\ref{app:energy} details the projection approximation,
operation accounting, and arithmetic-energy model.
Appendix~\ref{app:additional} provides additional validation controls,
supervised SQuAD results, full-model latency and energy measurements,
and language-model branch analyses.
Code and unit tests are available at \mbox{\url{https://github.com/Brain-Inspired-Computing-Lab/FLINT-EGAM}}.

\section*{AI use statement}
In this work, we used generative AI tools solely to assist with translation and improve the readability of the manuscript. Generative AI tools were not used to conduct the research itself.

\bibliography{refs}
\bibliographystyle{iclr2027_conference}
\clearpage
\appendix
\section*{Appendix}
\section{Arithmetic budgets and energy model}
\label{app:energy}
\paragraph{Arithmetic-energy subtotal.}
For Tables~\ref{tab:resources} and~\ref{tab:fineweb}, we use the 45\,nm reference arithmetic costs of \citet{horowitz2014energy} (Fig.~1.1.9):
FP32 multiplication at 3.7\,pJ, FP32 addition at 0.9\,pJ, and INT32 addition at 0.1\,pJ.
The estimated subtotal in $\mu$J is
\begin{equation}
E_{\rm arith}=10^{-6}\!\left(4.6N_{\rm MAC}+3.7N_{\rm mul}
                       +0.9N_{\rm FPadd}+0.1N_{\rm INTadd}\right).
\end{equation}
Here $N_{\rm MAC}$ counts multiply--accumulates, while $N_{\rm mul}$ and
$N_{\rm FPadd}$ count standalone operations.
The tables report analytic MAC budgets that include selected scalar-arithmetic
terms, whereas $N_{\rm MAC}$ in the energy model counts multiply--accumulates only.
The energy calculation uses this
operation-level decomposition, and it does not assign a uniform cost to the aggregate AC budget.
Memory, control, nonlinear/normalization, and unpriced shift/bit costs are outside this subtotal.
The estimate is an arithmetic cost model, not a measurement of total device energy.
WikiText combined energy averages the three checkpoints' observed gate
and slot statistics. Reference mixers retain representative-checkpoint ledgers. For FineWeb-Edu, slot terms use the nominal
$0.05\times256=12.8$ active slots per address and full write admission. These are budget assumptions, not measured slot occupancy. Its \flint{}
energy uses the selected checkpoint's mean event rate ($0.09975$).

\paragraph{WikiText combined APoT decomposition.}
The following operation-type ledger averages the three adopted
checkpoints and reconstructs the $3.25\,\mu$J entry in
Table~\ref{tab:lm}, per token and layer. Counts use observed gate/slot
statistics, and the table's nominal MAC/AC budgets are reported separately.
\begin{center}\small
\begin{tabular}{@{}lrrr@{}}
\toprule
Operation & Mean count & Cost (pJ) & Contribution ($\mu$J)\\
\midrule
FP32 MAC & $460,467.491$ & $4.6$ & $2.118150$\\
Standalone FP32 multiply & $12,917.965$ & $3.7$ & $0.047796$\\
Standalone FP32 add & $1,201,677.489$ & $0.9$ & $1.081510$\\
INT32 add & $1,042.978$ & $0.1$ & $0.000104$\\
\midrule
Total & & & $3.247561$\\
\bottomrule
\end{tabular}
\end{center}
The four approximated input projections contribute $790528$ FP32
additions within the FP-add row, priced at $0.9$\,pJ each.
Shared-scale multiplications remain in the standalone-multiply row.
The exclusions stated above also apply to this decomposition.

\paragraph{Two-term projection approximation.}
The post-training approximation in Eq.~\eqref{eq:apot} uses a
per-tensor scale $s$ for the four paths in Section~\ref{sec:arithmetic}.
Greedy residual decomposition quantizes $w/s$ with exponents in $[-8,0]$.
The shift-add budget assumes suitable operand representations and scale
folding into thresholds and normalization.

\paragraph{Relation to efficient arithmetic.}
ShiftAddNet replaces multiplications with shifts and additions
\citep{you2020shiftadd}, while LUT-GEMM uses lookup tables for quantized
matrix multiplication \citep{park2024lutgemm}.
Post-training quantization methods address complementary sources of error:
GPTQ uses approximate second-order information \citep{frantar2023gptq},
AWQ protects salient weights using activation statistics \citep{lin2024awq},
and SmoothQuant redistributes activation outliers into weights
\citep{xiao2023smoothquant}. QuIP\# uses incoherence processing and lattice
codebooks \citep{tseng2024quipsharp}. SpinQuant learns rotations to improve
quantization \citep{liu2025spinquant}.
Our evaluated approximation targets the memory's four input projection
paths, and the rest of the block retains its trained representation.

\paragraph{Memory projection and residual arithmetic.}
At width $512$, the four paths respectively contribute
$1024+131072+262144+1024=395264$ MACs per token.
Two-term evaluation adds at most $2(395264)$ shift-add operations to
the $471859.2$ AC budget, totaling $1262387.2$.
Read variance, the gate's energy feature, and per-slot scaling retain
$512+512+0.05\times256\times512=7577.6$ MAC budget units,
using the configured $5\%$ address activation.
The FP convention additionally counts $2d_v$ channelwise read-scaling
terms, and the shift-add budget folds these into the binary threshold.
Thus $R_{\rm FP}=R_2+2d_v$ in Eq.~\eqref{eq:arithmetic-budget}.
AC groups binary-selected additions, XNOR/popcount, and shift-add/subtract.

\paragraph{WikiText Mamba2 and xLSTM ledgers.}
Including the common PDiag, Mamba2 contributes $2176000$ MACs,
$133264$ standalone multiplications, and $1152$ additions per token
and layer. For xLSTM, these counts are $(2335744,268416,2192)$
in each mLSTM layer and $(722944,2688,4736)$ in the sLSTM layer.
Table~\ref{tab:lm} averages the seven mLSTM layers and one sLSTM layer.
The mLSTM ledger reuses the gated key $u_t=i_t k_t$ in both the
matrix and normalizer updates, avoiding a redundant matrix-wide multiply.
Mamba2 task state is $128+1024(128)=131200$ elements, and xLSTM includes matrix, normalizer, and stabilizer states, giving
$[7(263300)+2176]/8=230659.5$ elements per layer on average.
The nonlinear/normalization exclusion above includes Mamba2's gated RMSNorm.

\paragraph{Scaling the ledger.}
At width $768$, the four memory projections contribute
$1536+196608+589824+1536=789504$ MACs per token.
The nominal residual is $768+768+12.8\times768=11366.4$, and
the two-term AC budget is $871628.8+2(789504)=2450636.8$.
All-token projections are retained in the \flint{} budget.
The FineWeb Gated DeltaNet-2 ledger uses the checkpoint's six
$128\times128$ matrix states, $3932160$ projection MACs, and
$9216$ convolution MACs. Its recurrence contributes $3(98304)$
MACs, $98304+2(768)$ scalar multiplications, and $768$ additions.
Mamba2 uses $3753984$ projection and $7168$ convolution MACs, and its $1536\times128$ SSM state contributes two contractions
($393216$ MACs), decay/input/skip multiplications, and skip additions.
The common PDiag branch contributes $3(768)(192)$ projection MACs plus $192$ recurrence multiplications and $192$ additions.
Attention uses the causal mean prefix $(1024+1)/2$ in both tables.

\paragraph{Storage and whole-model scope.}
Task state counts the recurrent vector, matrix, or value/count bank, and the attention entry is its KV cache. Auxiliary shadow/convolution/gate
histories and the immutable address bank are separate from these entries.
For the large combined model, $192+192+256(768+1)=197248$
task-state elements occupy $770.5$\,KiB at FP32. Large Gated DeltaNet-2,
Mamba2, and attention have $384.75$, $768.75$, and $6144$\,KiB under
the same task-storage convention. These are logical payloads, not
peak training allocations. Including all twelve MLPs and the tied
vocabulary projection changes the principal arithmetic subtotal to
$518.87$\,$\mu$J/token for combined APoT, versus $583.98$, $593.73$,
and $606.69$ for FP Gated DeltaNet-2, Mamba2, and attention.
The same unpriced operations remain outside these whole-model subtotals.

\paragraph{Operand-level implementation check.}
A CPU reference validates dyadic exponent adjustment and FP32 accumulation,
packed 64-bit XNOR/popcount addresses, shift-subtract leak, and binary-input
output accumulation. Operands and accumulators are FP32, and address counts
are integer. Per-projection scales and floating-point normalization are
retained, with exceptional dyadic operands handled by a fallback.
Across eight layers and eight fixed sequences ($L=128/1024$),
all $64$ branch cells have identical binary decisions, with no
exceptional-operand fallbacks.
The largest connected absolute NLL difference is $5.79\times10^{-5}$.
This validates an arithmetic path, separately from GPU latency or
device-energy measurement.

\paragraph{Measured kernel cost on an FPGA-prototyped RV32 core.}
The arithmetic subtotal above prices a multiply above an addition. That pricing describes accumulate-only datapaths without a hardware multiplier, such as the FPGA prototype used here. To measure it, we ran the key projection
($512\times32$, int8 activations, data generated on the core, checksums
bit-exact with a NumPy reference) on an FPGA-prototyped RV32 core at
$100$\,MHz with a firmware build that contains no multiply instructions
(int8 multiply as an eight-step shift-and-add). The core rail is metered
by the board's Power Management Bus (PMBus) monitors. The three compute cores give identical
cycle counts, and dynamic power differs between the two kernels by $5\%$.
\begin{center}\small
\begin{tabular}{lrrr}
\toprule
Kernel (per weight) & Cycles & Dynamic energy (nJ) & Total energy (nJ)\\
\midrule
int8 multiply-accumulate & 99.5 & 170.8 & 1385\\
Two-term APoT shift-add & \textbf{38.0} & \textbf{62.2} & \textbf{526}\\
\bottomrule
\end{tabular}
\end{center}
The two-term projection takes $0.38\times$ the cycles and $0.36\times$
the measured dynamic energy of the int8 multiply-accumulate on this datapath. This is a kernel measurement on a soft
core, not a model energy.

\paragraph{Measured module cost on the same core.}
One token through the whole memory module at the paper's dimensions (128-bit
keys, 256 slots, 512-wide values, with popcount addressing, gated write, read,
standardize-and-binarize, and output projection on the binary read) was run on
the same core, with the four store paths evaluated as int8
multiply-accumulates or as two-term codes and everything else identical.
Write cost is taken at the checkpoints' mean admission of $0.80$.
\begin{center}\small
\begin{tabular}{lrr}
\toprule
Cycles per token & int8 store paths & Two-term store paths\\
\midrule
Four store paths ($395{,}264$ weights) & 39.4M & 15.1M\\
Addressing, write, read, threshold & 0.33M & 0.33M\\
Output projection on the binary read ($512\times512$) & 1.24M & 1.25M\\
\midrule
Total & 41.0M & \textbf{16.7M} ($0.41\times$)\\
\bottomrule
\end{tabular}
\end{center}
Dynamic power was equal in both arms, so the energy ratio is also
$0.41\times$. The output projection on the binary read costs $1.24$M cycles
for $512\times512$ weights against $26.1$M for the same-size int8 value
projection, $21\times$ cheaper on this core. The non-projection part of the
module is under $1\%$ of the int8 arm. The core's checksums match an
independent NumPy model of the module bit for bit.

\paragraph{Measured block and mixer cost on the same core.}
One token through the whole combined block (PDiag, \flint{} with its gate and
Householder update, \egam{}, MLP of width 2016) and through the
parameter-matched attention block of the attention arm (PDiag, four-head
attention with rotary position embedding (RoPE) over $L$ cached positions, MLP of width 1828) was run on
the same core. Every projection is an int8 multiply-accumulate and only
\egam{}'s four store paths differ between the two combined arms. \flint{} events fire on
$0.25$ and \egam{} writes occur on $0.75$ of the window's tokens.
\begin{center}\small
\begin{tabular}{lrrr}
\toprule
Cycles per token & Combined, int8 & Combined, two-term & Attention, $L=256$ / $1024$ / $2048$\\
\midrule
PDiag & 20.4M & 20.4M & 20.4M\\
Mixer & 68.6M & \textbf{44.3M} & 133.8M / 216.6M / 327.0M\\
MLP (2016 or 1828 wide) & 217.9M & 217.9M & 197.6M\\
Norms & 0.4M & 0.4M & 0.3M\\
\midrule
Block & 307.3M & \textbf{283.0M} & 352.1M / 434.9M / 545.3M\\
\bottomrule
\end{tabular}
\end{center}
The combined mixer with two-term store paths costs $44$M cycles per token
against $134$M, $217$M and $327$M for the attention mixer at $256$, $1024$
and $2048$ cached positions ($0.33\times$, $0.20\times$, $0.14\times$),
independent of the context length. At the block level, the parameter-matched
combined block carries a wider MLP, so the gap narrows to $283$M against
$352$M, $435$M and $545$M. Dynamic power was equal for every kernel within
$1\%$, so these are also the energy ratios on this core. Every checksum
matches an independent NumPy model of the blocks.

\paragraph{Baseline mixers on the same core.}
One token through the mixer of each Table~\ref{tab:lm} baseline other than
attention was run on the same core at the Table~\ref{tab:lm} dimensions. Each
baseline kernel executes the multiplications that the ledger above counts for
that mixer as int8 multiply-accumulates, the same arithmetic as the attention
block. The matrix states of these mixers do not fit in the core's data memory,
so each state row is generated on the core right before its update, outside
the timed region. The multiplications and the row writes are timed. The xLSTM
value is the mean over its seven mLSTM layers ($236.5$M cycles) and one sLSTM
layer ($54.7$M cycles), as in Table~\ref{tab:lm}. Every checksum matches an
independent NumPy model, and the combined block, timed again in the same run
as the baselines, gave the same count as above ($283.0$M). The table repeats
the combined and attention mixers of the table above for comparison.
\begin{center}\small
\begin{tabular}{lrrr}
\toprule
& & \multicolumn{2}{c}{Combined mixer relative to it}\\
\cmidrule(lr){3-4}
Mixer & Cycles per token & int8 & two-term\\
\midrule
Combined, int8 & 68.6M & -- & --\\
Combined, two-term & \textbf{44.3M} & -- & --\\
DeltaNet & 130.7M & $0.52\times$ & $0.34\times$\\
Gated DeltaNet-2 & 215.1M & $0.32\times$ & $0.21\times$\\
Gated DeltaProduct ($k=2$) & 228.7M & $0.30\times$ & $0.19\times$\\
Mamba2 & 209.6M & $0.33\times$ & $0.21\times$\\
xLSTM adaptation (layer mean) & 213.8M & $0.32\times$ & $0.21\times$\\
Attention, $L=256$ & 133.8M & $0.51\times$ & $0.33\times$\\
Attention, $L=1024$ & 216.6M & $0.32\times$ & $0.20\times$\\
Attention, $L=2048$ & 327.0M & $0.21\times$ & $0.14\times$\\
\bottomrule
\end{tabular}
\end{center}
With int8 multiply-accumulates in every mixer, the combined mixer
takes fewer cycles than every baseline row of the table
($0.21$--$0.52\times$). Two-term store paths lower this to
$0.14$--$0.34\times$. Dynamic power of the baseline kernels was within $1\%$
of that of the combined block in the same run, so the cycle ratios are also
the energy ratios on this core.

\section{Derivations and execution semantics}
\label{app:math}

\subsection{Segment recurrence}

Fix the input features, transition parameters, and hard gate sequence.
Using the notation of Section~\ref{sec:scan}, assume
$s_{j-1}=h_{e_{j-1}}$. Multiplying the intervening diagonal factors
in Eq.~\eqref{eq:flint} gives $\tilde h_{e_j}=q_j\odot s_{j-1}$, and applying $H_{e_j}$ then gives $s_j=h_{e_j}$.
Induction from $s_0=h_0$ proves equality at every event.
The same diagonal-product identity proves Eq.~\eqref{eq:reconstruct}
between events, including the event-free case $E=0$.

The equivalence is algebraic. Signed factors can be tracked through
sign parity and magnitude products, and implementations using logarithms
must handle zeros and finite-precision underflow consistently with the
reference. For fixed gate decisions, the schedules also define the same
derivatives with respect to transition parameters in exact arithmetic.
Gate-surrogate derivatives additionally require Eq.~\eqref{eq:gate-gradient},
including when the hard $g_t=0$. A fixed-mask recurrence alone does
not provide those counterfactual transformations.

\subsection{Parallel and recurrent memory schedules}
\label{app:memory}

Take $M_{0,m}=0$ and $C_{0,m}=0$. Expanding Eq.~\eqref{eq:memory} gives
\begin{align}
M_{t,m}&=\sum_{s=1}^{t}\lambda^{t-s}g^w_s A^w_{s,m}v_s,\\
C_{t,m}&=\sum_{s=1}^{t}\lambda^{t-s}g^w_s A^w_{s,m}.
\end{align}
For an unnormalized sum read, substitution yields
\[
r_t=\sum_{s=1}^{t}\lambda^{t-s}g^w_s
\langle A^r_t,A^w_s\rangle v_s.
\]
In matrix notation this is $R=SV$ with
$S=(A_rA_w^\top)\odot B$ and
$B_{t,s}=\ind[s\leq t]\lambda^{t-s}g^w_s$.

For the per-slot read, substitute the expanded $M_{t,m}$ into
Eq.~\eqref{eq:read} and interchange the finite sums over $m$ and $s$.
The coefficient of $v_s$ is exactly
$\omega_{t,s}/\max(N_t,1)$ from Eq.~\eqref{eq:memory-overlap}.
The count denominator and occupied-slot indicator retain their query-time
index $t$ in this substitution, and replacing them with write-time quantities
would change the read.

\subsection{Reflection rank and group reference values}
\label{app:rank}

\paragraph{Why each factor contributes at most one direction.}
For matrices $A$ and $B$ of the same size,
$AB-I=A(B-I)+(A-I)$, hence
\[
\rank(AB-I)\leq\rank(B-I)+\rank(A-I).
\]
Each generalized Householder factor differs from identity by a matrix
of rank at most one. Induction proves $\rank(H_t-I)\le k$, including
degenerate factors and singular products.
Since $T_t-D_t=g_t(H_t-I)D_t$, multiplication by $D_t$ cannot
increase rank, and $g_t=0$ makes the correction zero. This proves
both bounds in Eq.~\eqref{eq:rank}.

For Eq.~\eqref{eq:factor-norm}, write $z=(v^\top z)v+z_\perp$.
The factor maps this to $(1-\beta)(v^\top z)v+z_\perp$.
Orthogonality gives the stated squared-norm identity, and composing
nonexpansive factors with $\|D_t\|_2\le1$ proves the state bound.

\paragraph{When the group calculation applies.}
Assume the event operator for every $g\in G$ is itself a product of
at most $k$ factors, and these event operators realize a faithful real
representation $\pi$ of $G$. Applying Eq.~\eqref{eq:rank} to every
element yields
\begin{equation}
k\geq b(G),\qquad
b(G)=\min_{\pi\ {\rm faithful}}\max_{g\in G}\rank(\pi(g)-I).
\label{eq:budget}
\end{equation}
A finite-group representation can be made orthogonal by averaging
an inner product over the group. For an orthogonal matrix, the
minimum number of full reflections is its fixed-space codimension.
Full reflections ($\beta=2$) and identity factors ($\beta=0$) are
allowed in this idealized reference, and the sigmoid parameterization
approaches these endpoints.

\paragraph{$S_3$ and $A_5$.}
The standard two-dimensional representation of $S_3$ is faithful,
and a three-cycle has fixed-space codimension two.
The faithful icosahedral representation of $A_5$ lies in
$\mathrm{SO}(3)$, where every non-identity rotation has
fixed-space codimension two. For the lower bound in both cases,
a real finite-order matrix with $\rank(M-I)\leq1$ can have only
one non-unit eigenvalue, which must be real. It therefore cannot
represent a nontrivial element of odd order.
The presence of a three-cycle forces a maximum codimension of at
least two. Thus $b(S_3)=b(A_5)=2$.

\paragraph{$S_5$.}
The real irreducible representations have dimensions
$1,1,4,4,5,5,6$. A five-cycle acts trivially on the two
one-dimensional representations. On the standard four-dimensional
representation, its eigenvalues are the four nontrivial fifth roots
of unity, and the sign twist has the same action. For either
five-dimensional irreducible, the character is zero at all four
non-identity powers of the cycle, giving each fifth root multiplicity
one. For the six-dimensional irreducible the character is one at
those powers, giving multiplicity two for eigenvalue one and one
for each other fifth root. Every nontrivial such summand therefore
contributes rank four to $\pi(g)-I$. A faithful representation
must contain a summand on which the five-cycle acts nontrivially.
The standard representation attains the resulting lower bound,
so $b(S_5)=4$.

\paragraph{Relation to the trained network.}
The diagonal factor in $H\diag(a)$ may itself differ from identity
in many coordinates, and a learned classifier need not identify its
state with a faithful linear group representation.

\section{Training and evaluation details}
\label{app:protocol}

\subsection{Synthetic training}

For the state-tracking tasks in Section~\ref{sec:gates},
the learned-gate experiments use learning rates $0.001$ and $0.003$
with multiple seeds. The default budget is
$15$k steps, extended to $30$k for the $\rho=0.02$ and $0.05$
density cells. The locked schedule maintains the learning rate until
training accuracy exceeds $0.9$ in two consecutive readings, then
reduces it by a factor of ten.
Transition flags and schedule triggers are distinct recorded
quantities, and the published-reference battery uses a $0.6$ training
accuracy crossing for its transition flag.

\subsection{Gate parameterization}

For the LIF gate, the pre-reset accumulator and its update are
\[
c_t^-=\alpha c_{t-1}+\operatorname{softplus}(z_t),\qquad
g_t=\ind[c_t^->\theta],\qquad c_t=c_t^--\theta g_t.
\]
The straight-through expression is evaluated as
$g_{\rm hard}+(g_{\rm soft}-\operatorname{sg}(g_{\rm soft}))$,
so the cancelling soft terms are evaluated first.

The synthetic rate penalty is
$\eta(\bar g-1.2\rho)^2$. The reflection-strength head is initialized
near full reflections.

\subsection{Reference implementations and measurement environment}
\label{app:references}

Synthetic published references use the authors' implementations in
flash-linear-attention version $0.5.2$ \citep{yang2024fla}:
DeltaNet, Gated DeltaNet, Gated DeltaNet-2, and Gated DeltaProduct.
They use two heads of width $64$, negative-eigenvalue support,
and no short convolution. The initial budget is $3$k steps with cosine decay. Extended budgets are $15$k and $60$k with transition-triggered decay.
Sparse $\rho=0.1$ and dense $\rho=1$ are evaluated.

In the oracle experiment, \flint{} reaches $0.999/0.994$
position/final accuracy at $3$k steps. Gated DeltaProduct with $k=4$
reaches $0.9996/0.997$ in one of two extended-budget runs, first
crossing at approximately $17$k steps within a $60$k budget.

The always-dense vector Householder architectural reference reaches
$0.160/0.010$ position/final accuracy at $3$k steps and
$0.171/0.012$ at $15$k on sparse $S_5$. Its transition differs from
the combined diagonal-plus-reflection recurrence, so this comparison
does not isolate a change to the gate alone.
The three published rank-one delta-rule models record no transitions
in their $48$ sparse/dense and short/extended-budget cells.
At $L=512$, the successful Gated DeltaProduct $k=4$ run reaches
$0.819/0.405$ position/final accuracy.

\paragraph{Hardware and software.}
Experiments use a single NVIDIA RTX PRO 6000 Blackwell Workstation
Edition GPU with 96\,GB memory. The recorded environments are:
\begin{center}
\small
\begin{tabular}{@{}p{0.25\linewidth}p{0.68\linewidth}@{}}
\toprule
Component & Configuration\\
\midrule
GPU driver / CUDA & 575.51.02 / 12.8\\
Python / PyTorch & 3.12.12 / \textnormal{2.11.0.dev20251223+cu128}\\
Triton / host compiler & \textnormal{3.6.0+git9844da95} / GCC 12.3.0\\
Reference kernels & flash-linear-attention 0.5.2 \citep{yang2024fla}\\
Transformers & 4.57.3\\
NumPy & 2.4.1 in the custom-model environment and 2.3.5 in the FLA environment\\
\bottomrule
\end{tabular}
\end{center}
Both environments use the same PyTorch and Triton versions.
Language-model training uses bf16 autocast, and the fused \flint{}
state recurrence accumulates in FP32. The fast \flint{} path combines
a fused event loop with compiled counterfactual and glue operations.
All \egam{} forward functions use \textnormal{torch.compile(dynamic=False)}:
eight in the WikiText model and twelve in the FineWeb-Edu model.

\paragraph{Timing protocols.}
Table~\ref{tab:timing} measures randomly initialized blocks on synthetic
inputs, with a shared state-$64$ PDiag before each mixer and pre-norm
residual updates around every branch. All rows use the same FP32 affine
PDiag scan, compiled normalization and residual updates, and an outer
\textnormal{torch.compile(dynamic=False)} wrapper for inference.
The same known $\rho=0.1$ masks drive \flint{} events and
\egam{} writes. \flint{} uses fused token-axis kernels, and combined additionally
uses a chunked \egam{} slot recurrence with $256$ slots and key/value
width $128$. Its task state is $64+64+256(128+1)=33152$ elements, and the Delta blocks use $64+2\cdot64^2=8256$.
Combined inference uses packed XNOR/popcount addressing, $32$-token
slot-count scans, and $128$-token chunks for the memory-value recurrence.
Gradient-enabled execution uses the differentiable chunked implementation.
Two warmup calls precede twelve synchronized groups of ten calls, and
cyclic and reversed model orders balance each model's position.
We report the median group mean, with no new compilation during timing.
Forward--backward includes the output-squared-mean loss and
backpropagation, without an optimizer step or learned-gate counterfactuals.
These block timings use optimized scan/chunk kernels, and language-model
results in Tables~\ref{tab:lm} and~\ref{tab:fineweb} use the original
PDiag implementation and dense parallel \egam{} read.
The sequential/segment comparison uses two warmup
calls followed by five timed calls, or three at $L=8192$. CUDA is
synchronized before and after each timed group, and elapsed time is
divided by the number of calls.
For the Diagonal + \flint{} and combined language models,
Table~\ref{tab:lm} reports median throughput over 50-step float-training
windows, with CUDA synchronization at the logging boundary. Periodic
validation and checkpointing are followed by a timer reset.
These full-model windows include forward, backward, and optimizer work.
The combined median excludes the first 1200 optimizer steps.
For repeated configurations, the table averages the per-run medians.
For Table~\ref{tab:fineweb}, all models use the median of logged,
synchronized 50-step windows after step $1200$ through step $61400$.
The first window after each 1200-step boundary is excluded to remove
checkpoint/restart effects. Timer resets exclude periodic validation.
The isolated schedule control in Appendix~\ref{app:schedule-control}
instead uses ten warmups and nine alternating, synchronized groups of
ten calls, repeated in three processes.

\paragraph{Optimized-execution validation.}
Applying the optimized kernels to the three WikiText checkpoints gives
mean FP/APoT perplexity $26.703/26.713$ on the same $40$ validation
batches. Each seed and representation changes by less than $0.05\%$
relative to the chunked implementation before the packed-address/count
and outer-compilation changes. The learned shadow-gate computation
retains its original compilation boundary in this check.
On synthetic block inputs, the compiled bf16 outputs have relative
$L_2$ difference $0.0848$ from that implementation. This validation
concerns perplexity retention, distinct from the \flint{} parity test.

Arithmetic counts and runtime capture different aspects of efficiency.
FlashAttention and FlashAttention-2 optimize memory traffic and work
partitioning for exact attention \citep{dao2022flash,dao2024flash2}. Tiled Flash Linear Attention improves linear-RNN kernels through tiling
\citep{beck2025tfla}. These results motivate reporting measured throughput
alongside the analytic mixer budgets, rather than inferring runtime from
operation counts alone.

\subsection{Language-model configuration, training and evaluation}
\label{app:lm-eval}

\paragraph{Configuration.}
The Diagonal + \flint{} and combined configurations
in Table~\ref{tab:lm} use the following settings. Shared embeddings use the
GPT-2 vocabulary \citep{radford2019gpt2}, and parameter matching adjusts
the GELU MLP width.
\begin{center}
\small
\begin{tabular}{@{}p{0.36\linewidth}p{0.57\linewidth}@{}}
\toprule
Setting & Value\\
\midrule
Layers / residual width / vocabulary & 8 / 512 / 50,257\\
Sequence length / batch size & 1,024 / 16\\
Optimizer steps / training tokens & 14,400 / 235,929,600\\
Gradient accumulation & One batch per optimizer step\\
MLP hidden width & 2,594 (Diagonal + \flint{}) / 2,016 (combined)\\
Trainable parameters & 50,716,968 (Diagonal + \flint{}) / 50,717,488 (combined)\\
PDiag state / \flint{} state & 128 / 128 per layer, where present\\
\flint{} reflection budget / gate & $k=2$ / shadow-state threshold\\
\egam{} slots / key bits / value width & 256 / 128 / 512, one head\\
Address-threshold calibration & Nominal activation fraction $0.05$\\
Memory leak & $255/256$\\
Optimizer & AdamW, weight decay $0.1$\\
Schedule / gradient clipping & 300-step warmup, cosine decay / global norm $1$\\
\bottomrule
\end{tabular}
\end{center}
WikiText Delta-family references use four heads of width $128$,
negative-eigenvalue support, and no short convolution.
Mamba2 uses expansion two, state width $128$, head dimension $64$,
and a four-tap convolution. The xLSTM adaptation uses seven mLSTM
layers and one sLSTM layer at the second block, preserving the published
internal mixers in the shared backbone. Their GELU MLP widths are
$1175$ and $1408$, with $50{,}719{,}288$ and $50{,}720{,}824$
trainable parameters, respectively.
The controls of Table~\ref{tab:controls} use the combined optimizer
settings. The memory-only models have MLP widths $2275$ ($50{,}718{,}512$
parameters) and $2016$ ($48{,}594{,}712$, the combined initialization with
the \flint{} branch removed), and the random and periodic schedules keep
the learned write gate. Gated Slot Attention uses four heads of width
$128$, $128$ slots, no short convolution, and MLP width $1573$
($50{,}715{,}944$ parameters). Its learning rate $1.2\times10^{-3}$ was
selected from $\{3,6,12\}\times10^{-4}$ on seed $1234$ (PPL $31.607$,
$28.622$, $27.973$) before seeds $1235$ and $1236$.
MLP projection costs per token and layer are approximately $2.7$M MACs
for Diagonal + \flint{}, $2.1$M for the combined block,
and $1.9$M for attention, and they are outside the mixer budgets.

\paragraph{Training objective.}
Equation~\eqref{eq:allocation-loss} uses $\eta_F=5$ and $\eta_W=1$,
with event target $\rho_F=0.1$ and write floor $\rho_W=0.05$.
Terms are omitted when their branch is absent. The write penalty is
normalized by its target and applied separately to each memory layer.
These configurations use AdamW
\citep{loshchilov2019adamw} and the same training-token order.

\paragraph{Evaluation.}
The combined recipe was selected on validation perplexity and then
held fixed for the repeated runs. Each seed is evaluated after the
full training budget.
Perplexity is the exponential of mean next-token cross-entropy over
40 fixed validation batches of shape $16\times1024$, using data-offset
seeds $777000+i$ for $i=0,\ldots,39$. Recurrent states are initialized
afresh for each sequence. Paired float and two-term evaluations use the same
batches and compiled execution configuration, and the projection approximation
is specified in Appendix~\ref{app:energy}.

Extraction uses the BASED-adapted validation sets \citep{arora2024based}:
all 1,111 SWDE examples \citep{hao2011swde} and the first
1,000 SQuAD examples \citep{rajpurkar2016squad}.
The document and prompt are left-truncated or left-padded with EOS token
50,256 to 976 tokens. Evaluation uses batches of 32 and generates
24 greedy tokens, with no early stopping at EOS.
After lowercasing, stripping, and collapsing whitespace, a prediction
is correct when the normalized gold answer occurs within the generated
text. This is the extraction-accuracy protocol used in Table~\ref{tab:lm}.
Float and approximated models use identical examples.

\paragraph{Repeated runs.}
\label{app:lm-seeds}
The combined model uses seeds $1234$, $1235$, and $1236$,
with the same training-token order and paired float/APoT evaluation.
For every model, Table~\ref{tab:lm} averages PPL, extraction accuracy,
and per-run training throughput across these three seeds under the same
evaluation protocol.
Mamba2 and xLSTM select the configuration with lowest final validation
NLL on seed $1234$ and repeat it for seeds $1235$ and $1236$.

\begin{center}
\small
\setlength{\tabcolsep}{5pt}
\begin{tabular}{@{}lrr@{}}
\toprule
Seed & Combined float PPL & Combined two-term APoT PPL\\
\midrule
1234 & 26.781 & 26.779\\
1235 & 26.716 & 26.721\\
1236 & 26.619 & 26.627\\
\midrule
Mean & 26.705 & 26.709\\
Sample SD & 0.081 & 0.077\\
\bottomrule
\end{tabular}
\end{center}
DeltaNet's float PPL is $30.726\pm0.110$ and
Gated DeltaNet-2's is $29.325\pm0.173$ over the three seeds.
\flint{} and attention give $36.736\pm0.079$ and $28.823\pm0.005$.
Mamba2 and xLSTM give $26.765\pm0.098$ and $26.562\pm0.160$.
Diagonal and Gated DeltaProduct ($k=2$) give
$40.739\pm0.075$ and $29.876\pm0.108$, respectively.

\subsection{FineWeb-Edu configuration and data}
\label{app:fineweb}

Table~\ref{tab:fineweb} uses a fixed sample from the FineWeb-Edu
10BT release \citep{penedo2024fineweb}. Shard order is shuffled once
with seed $20260919$. Documents are assigned by the first eight
hexadecimal digits of SHA256(text), modulo $1000$: residues $0$--$4$
to validation, $5$--$9$ to test, and the rest to training.
The GPT-2 tokenizer and an EOS separator produce $1050106876$
training tokens and $2001697$ validation tokens. The test stream
is reserved, and reported PPL and configuration selection use validation.
Dataset revision, shard hashes, and stream hashes accompany the configurations.

\begin{center}
\small
\begin{tabular}{@{}p{0.38\linewidth}p{0.56\linewidth}@{}}
\toprule
Setting & FineWeb-Edu configuration\\
\midrule
Layers / residual width / vocabulary & 12 / 768 / 50,257\\
Sequence / batch / accumulation & 1,024 / 16 / 1\\
Optimizer steps / training tokens & 61,440 / 1,006,632,960\\
Training seeds & 1234, 1235, 1236, all four models\\
PDiag / \flint{} state, reflection budget & 192 / 192, $k=2$\\
\egam{} slots / key bits / value width & 256 / 128 / 768, leak $255/256$\\
MLP & GELU, width adjusted for parameter matching\\
Optimization & AdamW, 300-step warmup,
cosine decay, gradient norm clip 1\\
Evaluation & 40 fixed batches, batch 16, length 1024, offsets $777000+i$\\
\bottomrule
\end{tabular}
\end{center}

\begin{center}
\small
\begin{tabular}{@{}lrrr@{}}
\toprule
Mixer & Parameters & MLP width & Peak training (GiB)\\
\midrule
Combined & 122,536,392 & 3,040 & 38.11\\
Gated DeltaNet-2 & 122,536,380 & 1,695 & 35.02\\
Mamba2 & 122,533,956 & 1,811 & 29.16\\
Attention & 122,528,676 & 2,723 & 30.05\\
\bottomrule
\end{tabular}
\end{center}

Gated DeltaNet-2 uses six width-128 heads and four-tap short
convolutions. Mamba2 uses expansion two, SSM state width 128,
head dimension 64, and a four-tap convolution. These published
mixers replace the mixer sublayer in the common PDiag/pre-norm/GELU
backbone, and the comparison is not to their canonical full model stacks.
The \flint{} kernel pads its logical width-192 state to 256 internally,
without changing the logical state budget. Final-budget checkpoints
are evaluated before and after approximation. Configurations are
model-specific, and the complete selected-run configurations are
included with the reproducibility artifacts. Equal search effort is
not assumed. FineWeb-Edu and WikiText have different corpora and
budgets and are reported separately.

\paragraph{Repeated runs on FineWeb-Edu.}
Each FineWeb-Edu model was trained with seeds $1234$, $1235$ and $1236$ at
its selected configuration and the same training-token order, and
Table~\ref{tab:fineweb} reports three-seed means. The paired two-term
change is $0.003$ to $0.040$ PPL across the twelve runs, and the ordering of the four
models is the same in every seed. The same-width control without the
\flint{} branch was trained with the same three seeds and is $0.23$ to
$0.28$ PPL above the combined model of the same seed.

\begin{table}[h]
\centering\small
\caption{\textbf{FineWeb-Edu perplexity per seed.} FP / two-term APoT for
each seed, with the three-seed mean and sample SD of the FP value.}
\label{tab:fineweb-seeds}
\setlength{\tabcolsep}{3pt}
\begin{tabular}{lcccc}
\toprule
Model & Seed 1234 & Seed 1235 & Seed 1236 & FP mean $\pm$ SD\\
\midrule
Diagonal + \flint{} + \egam{} & \textbf{29.328 / 29.355} & \textbf{29.367 / 29.371} & \textbf{29.370 / 29.374} & $\mathbf{29.355\pm0.024}$\\
Gated DeltaNet-2 & 30.431 / 30.456 & 30.565 / 30.589 & 30.560 / 30.584 & $30.519\pm0.076$\\
Mamba2 & 30.698 / 30.735 & 30.854 / 30.891 & 30.807 / 30.847 & $30.786\pm0.080$\\
Attention & 31.213 / 31.223 & 31.241 / 31.256 & 31.188 / 31.205 & $31.214\pm0.027$\\
\midrule
Diagonal + \egam{} (no \flint{}) & 29.611 / 29.615 & 29.597 / 29.603 & 29.641 / 29.619 & $29.616\pm0.023$\\
\bottomrule
\end{tabular}
\end{table}

\subsection{Implementation specification}
\label{app:implementation}

This subsection specifies implementation details for the branches
in Section~\ref{sec:method}. It uses the normalized branch input $x_t$
and the states and address selectors defined there.

\paragraph{Normalization, initialization, and readout.}
Pre-norm and final normalization use
$\operatorname{RMSNorm}(x)=\gamma\odot x/
\sqrt{\operatorname{mean}(x^2)+10^{-6}}$.
For the final residual stream $x$, logits are
$30\tanh(\operatorname{head}(\operatorname{RMSNorm}(x))/30)$,
with head weights tied to the input embedding.
Embeddings are initialized with standard deviation $0.02$, and
residual-branch output weights use $0.02/\sqrt{2n_{\rm layers}}$,
with zero output biases where present.

\paragraph{Branch execution and gate surrogates.}
The parallel PDiag implementation of Eq.~\eqref{eq:pdiag} uses
32-token chunks. The \flint{} readout in Section~\ref{sec:flint}
acts directly on $h_t$, and RMSNorm is applied at the residual sublayer input.
With $p_t^F=\sigmoid(z_t)$, the \flint{} straight-through expression is
$\ind[z_t>0]+(p_t^F-\operatorname{sg}(p_t^F))$,
where $\operatorname{sg}$ denotes stop-gradient.

\paragraph{Write-gate features and address thresholds.}
For the write-gate features in Section~\ref{sec:allocation},
let $p_t^w=\sigmoid(z_t^w)$.
Training uses $g_t^w+p_t^w-\operatorname{sg}(p_t^w)$.
The gate projection starts with zero weights and bias one.
Key bits use threshold zero. A fixed query's overlap with a random
128-bit Bernoulli$(1/2)$ address has standard deviation
$\sigma=\frac{\sqrt{128}}{2}=\sqrt{32}$. The threshold in
Section~\ref{sec:egam} is approximately $73.3047$, so integer
overlap counts of at least $74$ activate a slot.
The hard key, address-overlap, and binary-read thresholds use
an arctangent surrogate derivative
\begin{equation*}
\varphi_s(z)=\frac{1}{s\,[1+(\pi z/s)^2]},\qquad
s=\begin{cases}
1, & \text{key/read thresholds},\\
\frac{\sqrt{128}}{2}, & \text{overlap thresholds}.
\end{cases}
\end{equation*}
Here $z$ is the pre-threshold value after subtracting the threshold.

\paragraph{Read normalization and gradients.}
The standardization in Eq.~\eqref{eq:binary-readout} acts across the
$d_v$ value channels using
$(r_t-\operatorname{mean}(r_t))/(\operatorname{std}_{\rm sample}(r_t)+10^{-5})$,
where the sample standard deviation uses correction one.
During parallel training, gradients pass through $\max(C_{t,m},1)$
where differentiable. The outer denominator $\max(N_t,1)$ in
Eq.~\eqref{eq:read} is stop-gradient. Occupancy and nonempty-match
indicators use hard comparisons, and the final binary read uses
$\varphi_1$ above.

\paragraph{Scan numerics.}
Segment products and the diagonal shadow are evaluated through
prefix sums of $\log(\max(|a_t|,10^{-30}))$ and integer sign parity.
Hard gate indices select event positions, and the fused event loop
converts its coefficients and state to FP32.

\section{Design analyses}
\label{app:analysis}

\subsection{Density, length, and reflection-budget sweeps}
\label{app:sweeps}

At density $0.5$, learned gate recall ranges from $0.503$ to $0.752$.
At density $1$, all four learned-LIF runs have realized firing
rate $1.000$, applying the transition at every token.

\begin{table}[ht]
\centering
\small
\caption{\textbf{Learned-LIF density sweep.} Final-position accuracy ranges over all four learning-rate/seed cells per row. Training length is $128$. The $512$ column evaluates the same checkpoints at four times that length.}
\label{tab:density}
\begin{tabular}{rcccc}
\toprule
$\rho$ & Steps & Transitions & Final, $L=128$ & Final, $L=512$\\
\midrule
0.02 & 30k & 4/4 & 0.960--1.000 & 0.558--0.886\\
0.05 & 30k & 4/4 & 0.980--1.000 & 0.466--0.687\\
0.1 & 15k & 4/4 & 0.968--0.999 & 0.053--0.439\\
0.2 & 15k & 4/4 & 0.890--0.991 & 0.009--0.024\\
0.5 & 15k & 0/4 & 0.053--0.373 & 0.006--0.011\\
1 & 15k & 2/4 & 0.141--0.994 & 0.010--0.014\\
\bottomrule
\end{tabular}
\end{table}

Training directly at length $512$ produces $0.987$--$1.000$
final accuracy at that same length for the learned-LIF cells.
Across the breadth study at $\rho=0.1$ and $k=4$, the oracle and
LIF configurations for $Z_5,S_3,S_4,A_5$ all transition
($32/32$ cells), with best position/final accuracy $1.000/1.000$
in each group.

\begin{table}[ht]
\centering
\small
\caption{\textbf{Reflection-budget sweep.} Oracle gates, $\rho=0.1$, training length $128$. Ranges include all four cells per setting.}
\label{tab:rank-sweep}
\begin{tabular}{lcccc}
\toprule
Group & $k$ & Transitions & Final, $L=128$ & Final, $L=512$\\
\midrule
$S_3$ & 1 & 4/4 & 1.000--1.000 & 0.981--1.000\\
$S_3$ & 2 & 4/4 & 1.000--1.000 & 0.935--1.000\\
$A_5$ & 1 & 0/4 & 0.031--0.110 & 0.018--0.019\\
$A_5$ & 2 & 4/4 & 0.762--0.962 & 0.071--0.231\\
$S_5$ & 1 & 0/4 & 0.021--0.033 & 0.007--0.019\\
$S_5$ & 2 & 0/4 & 0.058--0.602 & 0.006--0.032\\
\bottomrule
\end{tabular}
\end{table}

At $k=2$, $A_5$ reaches $0.991/0.962$ best position/final accuracy
while $S_5$ reaches $0.848/0.602$, and $S_3$ is solved at $k=1$.

\paragraph{Non-learned schedules.}
Under the Table~\ref{tab:gates} protocol ($\rho=0.1$, $L=128$, learning
rates $10^{-3}$ and $3\times10^{-3}$, two seeds), feeding the event path a
Bernoulli($0.12$) schedule gives $0/4$ transitions, position accuracy
$0.233$--$0.239$ and final accuracy $0.014$--$0.017$, and an every-eighth-token
schedule gives $0/4$ transitions, $0.231$--$0.244$, and $0.015$--$0.021$.
In Table~\ref{tab:gates}, the learned LIF gate gives $8/8$ transitions
across its eight-cell grid and $0.9998/0.9985$ best accuracy, and $4/4$
in the four-cell $\rho=0.1$ row of Table~\ref{tab:density}.

\subsection{Gate state-feature ablations}
\label{app:gate-ablations}

\paragraph{What happens when the gate fires?}
In successful uniform-event LIF cells, the relative displacement
$\|H_t\tilde h_t-\tilde h_t\|/\|\tilde h_t\|$ is approximately
$1$ at fired true events and $0.11$--$0.24$ at fired non-events.
The single-factor correction $|\beta v^\top z|$ is small for
near-orthogonal directions, but each firing incurs
Eq.~\eqref{eq:event-cost}'s cost.

In two uniform-event threshold checkpoints,
$\|w_{gh}\|/\|w_g\|$ is $0.98$ and $1.18$.
Removing the state-reading term leaves evaluation accuracy unchanged.
Contextual replay differs. A diagonal shadow reproduces one checkpoint's gate decisions exactly, but another checkpoint depends on features altered by reflections.

\subsection{Additional recall and timing results}
\label{app:recall-results}

\paragraph{Parameter sharing across the two functions.}
On the individual module tasks, the combined block stays
within $0.0007$ recall accuracy and one percentage point of tracking
accuracy of the single-module references.
A $12$-cell probe on the module-specific tasks compared the paired
block with alternating single-module blocks. The paired organization
matched the alternating reference's reported accuracy with $27\%$
fewer parameters in this probe. It places the two functions in
successive residual branches followed by one MLP
(Figure~\ref{fig:flint}a). Joint experiments retain single-module controls.

\begin{table}[ht]
\centering
\small
\caption{\textbf{Synthetic associative recall.}
Mean query accuracy over eight seeds. State counts refer to the
configured recurrent value state, ShiftSSM is a shift-based
exponential-kernel FIR baseline, and the continuous reference uses the
same task harness.}
\label{tab:recall}
\begin{tabular}{lrrrrr}
\toprule
Configuration & State & $p=4$ & $p=8$ & $p=16$ & $p=32$\\
\midrule
\egam{} & 32,768 & 0.999 & 0.999 & 0.999 & 0.998\\
ShiftSSM + \egam{} & 33,920 & 1.000 & 1.000 & 0.999 & 0.998\\
Continuous reference & -- & 1.000 & 1.000 & 1.000 & 1.000\\
\bottomrule
\end{tabular}
\end{table}

The binary recall runs have a worst recorded seed accuracy of
$0.992$ over the $96$ evaluated runs. In the fixed-pair length study,
the two-layer attention reference transitions in $3/8$ to $6/8$
seeds depending on length, while the store configurations transition
in all eight seeds. These results concern this synthetic task
and training configuration.

\paragraph{Erase writes for rebinding.}
Rebinding in Table~\ref{tab:joint} fails because the additive store
averages repeated writes to the same key. Eq.~\eqref{eq:memory} adds
every admitted write into the selected slots, so after two writes to
key $k$ the slots hold $v_1+v_2$ and the query reads their mean. An
erase-then-write replaces the selected content instead,
\begin{equation}
M_{t,m}=M_{t-1,m}+g^w_tA^w_{t,m}\,(v_t-M_{t-1,m}),
\label{eq:erase}
\end{equation}
and the write counter becomes an occupancy flag
$O_{t,m}=\max(O_{t-1,m},\,g^w_tA^w_{t,m})$ over which the read of
Eq.~\eqref{eq:read} averages. With the same $256$ slots and a fixed
disjoint slot codebook over the four keys (four blocks of $64$ slots,
STORE$_k$ writing to and QUERY$_k$ reading from block $k$), the erase
write raises rebinding query accuracy as Table~\ref{tab:erase} shows
(oracle gates, two learning rates, two seeds). It adds one masked
subtraction per admitted write and no state. The language-model store
keeps the additive write.

\begin{table}[h]
\centering\small
\caption{\textbf{Erase-then-write on the rebinding task.} Query accuracy
ranges over four cells (two learning rates and two seeds), same $256$
slots and codebook, training length $128$.}
\label{tab:erase}
\begin{tabular}{lcc}
\toprule
Write rule & $L=128$ & $L=512$\\
\midrule
Additive (Eq.~\eqref{eq:memory}) & 0.809--0.835 & 0.285--0.341\\
Erase-then-write (Eq.~\eqref{eq:erase}) & \textbf{0.999--1.000} & \textbf{0.674--0.788}\\
\bottomrule
\end{tabular}
\end{table}

\paragraph{Extended mixer timings.}
\label{app:timing}
At $\rho=0.1$ and $k=4$, the expected number of selected Householder
factors is $0.4$ per token. This counts transition applications,
not interchangeable units of work across vector and matrix states.
Gate decisions match exactly in the reported sequential/segment comparison.
The gradient difference reported in Section~\ref{sec:efficiency}
is at the recorded fused-backward reproducibility floor.
Table~\ref{tab:timing-all} reports the original isolated-mixer timings
across lengths and projection precisions. These exclude the PDiag,
normalization, and residual work included in Table~\ref{tab:timing}.

\begin{table}[ht]
\centering
\small
\caption{\textbf{Isolated-mixer timing by length.}
Batch $128$, width $128$, known-mask density $0.1$. PDiag, normalization, and residual updates are excluded.
Each triplet corresponds to $L=128/512/2048$, and times are ms.}
\label{tab:timing-all}
\begin{tabular}{lcc}
\toprule
Mixer & Forward & Forward + backward\\
\midrule
\flint{}, fp32 & 0.35 / 0.37 / 0.77 & 1.2 / 1.3 / 4.5\\
\flint{}, bf16 projections & 0.44 / 0.45 / 0.76 & 1.3 / 1.3 / 3.2\\
DeltaNet & 0.59 / 0.56 / 2.33 & 1.7 / 1.9 / 6.8\\
Gated DeltaNet & 0.68 / 0.67 / 2.39 & 2.0 / 2.3 / 7.3\\
Gated DeltaNet-2 & 0.82 / 0.84 / 4.73 & 2.4 / 3.3 / 15.1\\
Gated DeltaProduct ($k=4$) & 0.81 / 1.48 / 6.62 & 2.2 / 4.4 / 19.3\\
\bottomrule
\end{tabular}
\end{table}

\subsection{Checkpoint retrieval as a controlled intervention}
\label{app:checkpoint}

An additional intervention studies whether associative storage can
preserve a continuous composition state across long inert gaps.
At known segment boundaries, an external schedule writes the
trained mixer's state under a fresh key and restores it before the
next active segment. The shadow state is included when needed by
the gate. This uses non-leaky continuous storage and oracle
checkpoint timing, separately from the learned language-model
configuration. An exact-state-copy control isolates
retrieval error from the subsequent recurrent computation.

\begin{table}[ht]
\centering
\small
\caption{\textbf{Checkpoint intervention.}
Final-segment accuracy for shadow-state / true-state gate models.
Random keys use activation fraction $0.05$.
The selected code has zero overlap among activated slot sets.
All conditions use the same streams as their matched controls.}
\label{tab:checkpoint}
\begin{tabular}{rrcccc}
\toprule
Gap length & Gaps & No store & Random keys & Zero overlap & Exact copy\\
\midrule
1024 & 1 & 0.862 / 0.916 & 0.995 / 1.000 & 0.995 / 1.000 & 0.995 / 1.000\\
1024 & 2 & 0.536 / 0.288 & 0.938 / 0.979 & 0.982 / 0.997 & 0.982 / 0.997\\
1024 & 4 & 0.094 / 0.026 & 0.516 / 0.623 & 0.867 / 0.934 & 0.867 / 0.934\\
1024 & 8 & 0.004 / 0.006 & 0.009 / 0.026 & 0.365 / 0.444 & 0.365 / 0.444\\
4096 & 1 & 0.095 / 0.184 & 1.000 / 1.000 & 1.000 / 1.000 & 1.000 / 1.000\\
4096 & 4 & 0.013 / 0.006 & 0.436 / 0.654 & 0.860 / 0.893 & 0.860 / 0.893\\
\bottomrule
\end{tabular}
\end{table}

The single-gap retrieval matches exact copying, whereas increasing
checkpoint count exposes overlap among random address sets
(Table~\ref{tab:checkpoint}). A zero-overlap code selected from
$2048$ random candidates matches the copy control across the
evaluated conditions. At eight gaps the copy control itself reaches
$0.365/0.444$, separating residual composition errors from
cross-key interference.

\section{Additional validation}
\label{app:additional}

\subsection{Paired projection-approximation controls}
\label{app:additional-lm}

Combined approximation targets the four memory projection paths.
For the reference mixers, the same two-term exponent range is applied
to their linear projections (including headwise linear projections for
xLSTM), leaving recurrence and convolution arithmetic unchanged.
Approximation is paired within each checkpoint and uses no additional
training. Applying it to the WikiText Mamba2 and xLSTM checkpoints
in Table~\ref{tab:lm} gives PPL $26.807\pm0.106$ and
$26.613\pm0.170$, respectively (mean $\pm$ sample SD over three seeds).
The selected FineWeb-Edu checkpoint comparisons (seed $1234$, all seeds in Table~\ref{tab:fineweb-seeds}) are:

\begin{center}\small
\begin{tabular}{lrrrr}
\toprule
& \multicolumn{2}{c}{Validation PPL} & \multicolumn{2}{c}{$E_{\rm arith}$ ($\mu$J/token/layer)}\\
\cmidrule(lr){2-3}\cmidrule(lr){4-5}
Configuration & FP & Two-term & FP & Two-term\\
\midrule
Combined & 29.328 & 29.355 & 9.17 & 6.96\\
Gated DeltaNet-2 & 30.431 & 30.456 & 21.89 & 10.91\\
Mamba2 & 30.698 & 30.735 & 21.89 & 11.39\\
Attention & 31.213 & 31.223 & 16.52 & 9.93\\
\bottomrule
\end{tabular}
\end{center}
Energy uses the identical operation-type pricing and exclusions of
Appendix~\ref{app:energy}, with output scales retained. These controls
separate approximation tolerance from the different recurrent arithmetic
that remains after the projection conversion.

\subsection{Supervised SQuAD evaluation}
\label{app:supervised-squad}

Each pretrained WikiText model is fine-tuned for 5000 steps with batch
16 and context 1024, using answer-token supervision. A hash-based split
holds out 5\% of training contexts for internal diagnostics, and the final fixed-budget checkpoint is evaluated on 1000 official-validation
questions selected by question-ID SHA256 order. Prompts use context
windows of at most 768 tokens with half-window stride and up to 32
greedy answer tokens. Among nonempty window predictions, the answer
with highest mean generated-token log probability is selected.
EM and token F1 use official SQuAD normalization and maximum over
gold answers. Table~\ref{tab:supervised-squad} is a separate supervised
evaluation, distinct from the zero-shot substring-containment metric
in Table~\ref{tab:lm}.

\begin{table}[ht]
\centering\small
\caption{\textbf{Supervised SQuAD on a fixed 1000-question subset.}
Mean $\pm$ sample SD over three training seeds, and scores are percentages.
FP and two-term evaluation use the same fine-tuned checkpoint.}
\label{tab:supervised-squad}
\setlength{\tabcolsep}{4pt}
\begin{tabular}{lrrrr}
\toprule
& \multicolumn{2}{c}{FP} & \multicolumn{2}{c}{Two-term}\\
\cmidrule(lr){2-3}\cmidrule(lr){4-5}
Configuration & EM & F1 & EM & F1\\
\midrule
\csname @@input\endcsname tables/squad_rows.tex
\bottomrule
\end{tabular}
\end{table}
There is no memory projection to approximate in the \flint{}-only arm.
For combined, the paired means are $13.80/21.61$ EM/F1 before conversion
and $12.53/20.32$ afterwards, and other architectures' results are reported
under the same protocol.

\subsection{Identical-recurrence schedule control}
\label{app:schedule-control}

We replay a trained WikiText checkpoint with the same projected
coefficients, initial state, and frozen hard gates under token and event
schedules. Both schedules project at every token, and the event timer includes
count/max synchronization, indexing, gathering, and reconstruction.
The recurrence comparison therefore isolates scheduling, including its
overhead. Each condition uses four fixed batches and three process
repetitions, with the synchronized timing protocol in
Appendix~\ref{app:references}.

\begin{table}[ht]
\centering\small
\caption{\textbf{Schedule control across batch size and length.}
Median token/event speed ratio over 12 cells. Greater than one favors
event scheduling. FP32 errors are maxima over layers and cells.}
\label{tab:schedule-control}
\begin{tabular}{rrrcc}
\toprule
Batch & Length & FP32 recurrence speedup & State relative $L_2$ & Output relative $L_2$\\
\midrule
\csname @@input\endcsname tables/schedule_control_rows.tex
\bottomrule
\end{tabular}
\end{table}

The corresponding bf16-projection/FP32-state recurrence speedups at
batch 16 are $0.683$, $0.972$, $1.402$, and $1.888$ for
$L=512,1024,2048,4096$. Short-sequence overhead and larger-context
savings coexist. Whole-model forward replay gives median speed ratios
$0.941$, $1.010$, $1.044$, and $1.049$ at these lengths. In that
connected replay downstream gates are recomputed, so numerical changes
can alter gate decisions. The frozen-gate numerical comparison is the
isolated recurrence table, not an assertion of identical full-model outputs.

\paragraph{Batch event utilization.}
The most active layer of each combined seed has mean/max
event counts $614.1/692.0$, $577.3/663.8$, and $687.9/753.5$
over 40 batches at $B=16,L=1024$ (layers 6, 2, and 4, counting from one).
The mean per-batch utilization $\operatorname{mean}_bE_b/\max_bE_b$
is $0.888$, $0.870$, and $0.913$, respectively. A global event-rate
target constrains total events but does not determine padded batch work.

\paragraph{State and normalization diagnostics.}
At a same-prefix extension to $L=8192$, the final \flint{} layer's
tail-state norm can become small ($4.98\times10^{-5}$,
$3.99\times10^{-4}$, $1.33\times10^{-8}$ across the three
combined seeds). This concerns the composition state, whose output is
the affine readout in Section~\ref{sec:flint}, rather than the full residual
stream. Nonexpansiveness controls amplification but does not guarantee
information retention. Separately, for an occupied-match count $N>0$,
standardizing $u/N$ with denominator $\operatorname{std}(u/N)+\epsilon$
equals $(u-\operatorname{mean}(u))/(\operatorname{std}(u)+N\epsilon)$.
This identifies the role of the outer average after standardization, and the per-slot count normalization remains a separate operation.

\subsection{\texorpdfstring{Full-model inference latency with learned gates}{Full-model inference latency with learned gates}}
\label{app:latency}

Table~\ref{tab:latency} times the complete trained models of
Tables~\ref{tab:lm} and \ref{tab:fineweb} (the same checkpoints and
settings, seed $1234$, embedding through vocabulary head) with their
learned gates, bf16 autocast, FP32 weights and state, on the GPU of
Table~\ref{tab:timing}. The \flint{} event loop runs as the fused state
path of Table~\ref{tab:timing}, \egam{} as compiled PyTorch, and the
baselines with their library kernels, with no CUDA-graph replay for any
model. Each cell is the median over nine
synchronized groups of ten validation inputs (offsets $777000+i$), or five
groups of three inputs when $B\times L>16384$, after two warmup passes.
The xLSTM adaptation is configured for context $1024$ and does not run at
$4096$. These are GPU latencies of the current implementation. The GPU runs two-term weights through the same floating-point units as FP
weights, so this table does not measure the shift-add path. That path is
measured for the \egam{} module and the combined mixer on the FPGA-prototyped
RV32 core of Appendix~\ref{app:energy}.
The complete model, with learned gates and a
compiled-PyTorch implementation, stays within $1.2$--$1.3\times$ of the
hand-tuned kernels of DeltaNet and Mamba2 on WikiText-103, and within
$1.0$--$1.1\times$ of Gated DeltaNet-2 and $1.1$--$1.3\times$ of Mamba2 on FineWeb-Edu.

\begin{table}[ht]
\centering\small
\caption{\textbf{Full-model forward latency with learned gates.}
Median ms per forward call over $B$ sequences of $L$ tokens.}
\label{tab:latency}
\setlength{\tabcolsep}{4pt}
\begin{tabular}{lrrrr}
\toprule
& $B{=}1$ & $B{=}16$ & $B{=}1$ & $B{=}16$\\
Model & $L{=}1024$ & $L{=}1024$ & $L{=}4096$ & $L{=}4096$\\
\midrule
\multicolumn{5}{l}{\emph{WikiText-103, 50.7M parameters}}\\
\csname @@input\endcsname tables/latency_grid_small_rows.tex
\midrule
\multicolumn{5}{l}{\emph{FineWeb-Edu, 122.5M parameters}}\\
\csname @@input\endcsname tables/latency_grid_large_rows.tex
\bottomrule
\end{tabular}
\end{table}

\paragraph{Measured GPU energy per forward.}
Table~\ref{tab:gpu_energy} reports the device energy of the same forward
calls on the GPU of Table~\ref{tab:latency}, read from the NVIDIA Management Library (NVML) total-energy
counter around synchronized groups of at least two seconds (median of five
groups), with the idle power measured on the free device before each model
($81$--$99$\,W) subtracted for the value in parentheses. No other process was on the
GPU. The GPU does not run at constant power: every model draws
$150$--$210$\,W at $B{=}1$ and $450$--$540$\,W at $B{=}16$, so energy
follows latency. The combined WikiText model uses $1.09$--$1.27\times$ the
total energy of DeltaNet and $1.13$--$1.32\times$ that of Mamba2 across the grid. The FineWeb-Edu model uses
$1.01$--$1.08\times$ the total energy of Gated DeltaNet-2 and $1.17$--$1.24\times$ that of Mamba2. These are measurements of
the current GPU implementation, not of the arithmetic model of
Appendix~\ref{app:energy}.
\begin{table}[ht]
\centering\scriptsize
\caption{\textbf{Measured GPU energy per forward call, learned gates.}
Total mJ per call, with the idle-subtracted value in parentheses (NVML counter, median of five groups). A dash marks a cell that was not run.}
\label{tab:gpu_energy}
\setlength{\tabcolsep}{4pt}
\begin{tabular}{lrrrr}
\toprule
& $B{=}1$ & $B{=}16$ & $B{=}1$ & $B{=}16$\\
Model & $L{=}1024$ & $L{=}1024$ & $L{=}4096$ & $L{=}4096$\\
\midrule
\multicolumn{5}{l}{\emph{WikiText-103, 50.7M parameters}}\\
\csname @@input\endcsname tables/energy_rows_small.tex
\midrule
\multicolumn{5}{l}{\emph{FineWeb-Edu, 122.5M parameters}}\\
\csname @@input\endcsname tables/energy_rows_large.tex
\bottomrule
\end{tabular}
\end{table}

\paragraph{Edge SoC: Jetson Orin latency and rail energy.}
Table~\ref{tab:orin} repeats the measurement on an NVIDIA Jetson Orin
(JetPack~6.2, MAXN) for the models of Tables~\ref{tab:lm} and
\ref{tab:fineweb} in the execution path of Table~\ref{tab:latency}. It reports the median latency per forward call and the energy of the \texttt{VDD\_CPU\_GPU\_CV} rail per call, from INA3221 monitors sampled at 50\,Hz with idle power subtracted, as the median of three groups of at least three seconds. On this device the combined WikiText model runs at
$1.03$--$1.17\times$ the attention model's latency and $1.02$--$1.11\times$
its rail energy over the three cells, and the FineWeb-Edu model at
$0.98$--$1.11\times$ and $0.94$--$1.00\times$. Against Mamba2 the ranges are $1.13$--$1.19\times$ and $1.06$--$1.18\times$ on WikiText-103 and $1.07$--$1.14\times$ and $1.02$--$1.08\times$ on FineWeb-Edu. Mamba2 runs with its fused
kernels (its causal convolution dependency was built from source for the
JetPack PyTorch). The xLSTM adaptation runs at $L{=}1024$ only.
\begin{table}[ht]
\centering\scriptsize
\caption{\textbf{Jetson Orin: latency and rail energy per forward call, learned gates.}
Median ms and idle-subtracted \texttt{VDD\_CPU\_GPU\_CV} mJ per call. A dash marks a cell that was not run.}
\label{tab:orin}
\setlength{\tabcolsep}{3pt}
\resizebox{\linewidth}{!}{%
\begin{tabular}{lrrrrrr}
\toprule
& \multicolumn{3}{c}{Latency (ms)} & \multicolumn{3}{c}{Rail energy (mJ)}\\
\cmidrule(lr){2-4}\cmidrule(lr){5-7}
Model & $B{=}1$, $L{=}1024$ & $B{=}4$, $L{=}1024$ & $B{=}1$, $L{=}4096$ & $B{=}1$, $L{=}1024$ & $B{=}4$, $L{=}1024$ & $B{=}1$, $L{=}4096$\\
\midrule
\multicolumn{7}{l}{\emph{WikiText-103, 50.7M parameters}}\\
\csname @@input\endcsname tables/orin_rows_small.tex
\midrule
\multicolumn{7}{l}{\emph{FineWeb-Edu, 122.5M parameters}}\\
\csname @@input\endcsname tables/orin_rows_large.tex
\bottomrule
\end{tabular}}
\end{table}

\paragraph{Perplexity at longer context.}
With $B\times L$ fixed and the same 40 validation batches, the combined
WikiText-103 model's perplexity at $L=8192$ is $26.78$ / $26.82$ / $26.64$
against $26.78$ / $26.72$ / $26.62$ at $L=1024$ for seeds 1234 / 1235 /
1236, within $0.4\%$ in every seed. The attention model goes from $28.83$
to $48.70$ at the same lengths.

\subsection{\texorpdfstring{The \flint{} branch inside the trained language models}{The FLINT branch inside the trained language models}}
\label{app:flint-lm}

Table~\ref{tab:quotes} splits the 40 validation batches of the
Table~\ref{tab:lm} evaluation ($655{,}360$ tokens per seed) by quotation
marks and compares the combined model with the two models without \flint{}
of Table~\ref{tab:controls}. Tokens inside
quotations are $8.4\%$ of the stream. Against the same-width model without
\flint{}, the combined model is $0.40$ / $0.21$ / $0.50$ PPL lower inside
quotations and $0.01$ to $0.05$ lower outside for seeds 1234 / 1235 / 1236. The
parameter-matched control of Table~\ref{tab:controls} is $0.18$ to $0.30$ PPL
lower than the combined model outside quotations, and the two are within
$0.17$ PPL inside them.

\begin{table}[h]
\centering\small
\caption{\textbf{Perplexity inside and outside quotations, WikiText-103.}
Seeds 1234 / 1235 / 1236, same 40 validation batches, quote tokens excluded
from both sets. Bold marks the lowest value per seed.}
\label{tab:quotes}
\begin{tabular}{lcc}
\toprule
Model & Inside quotations ($8.4\%$) & Outside quotations\\
\midrule
Combined (Table~\ref{tab:lm}) & \textbf{32.748} / 32.934 / \textbf{32.664} & 25.946 / 25.856 / 25.785\\
Diagonal + \egam{}, combined width & 33.149 / 33.143 / 33.165 & 25.960 / 25.906 / 25.831\\
Diagonal + \egam{}, parameter-matched & 32.916 / \textbf{32.803} / 32.730 & \textbf{25.650} / \textbf{25.619} / \textbf{25.605}\\
\bottomrule
\end{tabular}
\end{table}

In seeds 1235 and 1236 one \flint{} layer fires at
quotation marks, with event rate $0.98$ and $1.00$ at quote tokens against
$0.56$ and $0.04$ over that layer. Disabling every \flint{} event at
inference raises the perplexity inside quotations by $1.03$ and $2.50$
PPL against $0.32$ and $0.22$ outside (Table~\ref{tab:quotes-off}). In seed
1234 no layer specializes to quotation marks (the most active layer fires
at $0.71$ of quote tokens against $0.60$ overall), and disabling the events
raises perplexity by $0.13$ inside and $0.15$ outside. In the WikiText
models the \flint{} branch therefore contributes to prediction inside quoted
speech. In seeds 1235 and 1236 this is consistent with a state that marks
quoted spans.

\begin{table}[h]
\centering\small
\caption{\textbf{\flint{} events at quotation marks and the effect of
disabling them at inference.} WikiText-103, same batches as
Table~\ref{tab:quotes}.}
\label{tab:quotes-off}
\begin{tabular}{lccc}
\toprule
Seed & \shortstack{Event rate at quote tokens\\(that layer's overall rate)} & \shortstack{PPL inside quotations\\events on / off} & \shortstack{PPL outside\\events on / off}\\
\midrule
1234 & 0.71 (0.60), most active layer & \textbf{32.75} / 32.88 & \textbf{25.95} / 26.10\\
1235 & 0.98 (0.56) & \textbf{32.93} / 33.96 & \textbf{25.86} / 26.18\\
1236 & 1.00 (0.04) & \textbf{32.66} / 35.16 & \textbf{25.79} / 26.01\\
\bottomrule
\end{tabular}
\end{table}

Table~\ref{tab:block-s5} runs the sparse $S_5$ task of
Table~\ref{tab:gates} ($\rho=0.1$, $L=128$, learning rates $10^{-3}$ and
$3\times10^{-3}$, seeds $0$ and $1$, $15$k steps) on a block with the
Table~\ref{tab:lm} organization (PDiag, \flint{}, \egam{}, MLP) at the
Table~\ref{tab:gates} width ($d_{\rm model}=128$, $256$ slots), changing
only the gate between rows and removing the \flint{} branch in the last
row. Each cell is the range of the best per-position accuracy over the
four runs. Without the \flint{} branch the block does not track the
permutation, and neither does a random schedule at the same event rate.
Both learned gates track it, and the gate the language model uses
has the higher accuracy at four times the training length.

\begin{table}[h]
\centering\small
\caption{\textbf{Sparse $S_5$ tracking with the Table~\ref{tab:lm} block
organization at the Table~\ref{tab:gates} width.} Best per-position
accuracy over four runs, trained at $L=128$.}
\label{tab:block-s5}
\begin{tabular}{lcc}
\toprule
Block & $L=128$ & $L=512$\\
\midrule
With \flint{}, learned shadow-state gate (the LM gate) & \textbf{0.9997--1.000} & \textbf{0.83--0.91}\\
With \flint{}, learned LIF gate (the Table~\ref{tab:gates} gate) & 0.999--1.000 & 0.77--0.82\\
With \flint{}, Bernoulli($0.12$) schedule & 0.26--0.27 & 0.08\\
\flint{} branch removed & 0.18--0.19 & 0.05\\
\bottomrule
\end{tabular}
\end{table}

Table~\ref{tab:lm-s5} repeats the sparse $S_5$ test on the
trained language models. Each WikiText-103 checkpoint of
Table~\ref{tab:controls} is fine-tuned on the same task ($\rho=0.1$,
$L=128$, batch $128$, $15$k steps, AdamW at $1.2\times10^{-3}$, one recipe
for every row). The token embedding and the tied output layer are replaced by
ones for the $120$ group elements, and every other weight starts from the
checkpoint. The rows with a fixed schedule keep their Bernoulli($0.10$) or
every-10th-token schedule, and the learned gate keeps its rate target, a mean
event rate of $0.1$ over the layers. The table gives per-position accuracy on
$2{,}048$ held-out sequences at $L=128$. The last row is a reference
without a model, the accuracy of predicting the most recent group token (a
non-identity token, which changes the running product) in place of the
product.

\begin{table}[h]
\centering\small
\caption{\textbf{Sparse $S_5$ tracking with the Table~\ref{tab:controls}
checkpoints.} Per-position accuracy at $L=128$ after fine-tuning each
WikiText-103 checkpoint on the task. Bold marks the highest accuracy of each
seed. The last row uses no model.}
\label{tab:lm-s5}
\begin{tabular}{lccc}
\toprule
Checkpoint & Seed 1234 & Seed 1235 & Seed 1236\\
\midrule
Combined, learned events (Table~\ref{tab:lm}) & \textbf{0.994} & \textbf{0.954} & \textbf{0.980}\\
Combined, Bernoulli(0.10) events & 0.421 & 0.520 & 0.625\\
Combined, every-10th-token events & 0.634 & 0.447 & 0.679\\
Diagonal + \egam{} (parameter-matched, MLP 2275) & 0.159 & 0.328 & 0.195\\
Diagonal + \egam{} (combined width, MLP 2016) & 0.233 & 0.233 & 0.169\\
\midrule
Reference without a model (copy the most recent group token) & 0.159 & 0.159 & 0.159\\
\bottomrule
\end{tabular}
\end{table}

Only the checkpoints with learned events exceed $0.679$, and the
two models without \flint{} stay at $0.328$ or below. With learned events the
first \flint{} layer fires on $0.915$ / $0.900$ / $0.786$ of the group tokens
and on $0.013$ / $0.000$ / $0.013$ of the identity tokens for seeds 1234 /
1235 / 1236. A second layer (layer 6 / 2 / 4, counting from one) fires on $0.999$ or more of the
group tokens in every seed and on $0.659$ / $0.711$ / $0.655$ of the identity
tokens. In seed 1235 a third layer fires on $0.078$ of the group tokens, and
no other layer fires on more than $0.001$ of the tokens of either kind.

\end{document}